%% file: main.tex
\documentclass[10pt,twocolumn,letterpaper]{article}

\usepackage[pagenumbers]{cvpr} 

\input{preamble}

\definecolor{cvprblue}{rgb}{0.21,0.49,0.74}
\usepackage[pagebackref,breaklinks,colorlinks,allcolors=cvprblue]{hyperref}

\def\confName{CVPR}
\def\confYear{2027}

\title{Learning Latent Skills for Hierarchical World Models}

\author{%
Muyang Lyu\textsuperscript{1,2,3,$\dagger$}\quad
Tianqiu Zhang\textsuperscript{1,2,3,$\dagger$}\quad
Fang Fang\textsuperscript{1,3}\quad
Si Wu\textsuperscript{1,2,3,*}\\[4pt]
{\small \textsuperscript{1}Peking-Tsinghua Center for Life Sciences, Academy for Advanced Interdisciplinary Studies,}\\
{\small IDG/McGovern Institute for Brain Research, Peking University}\\
{\small \textsuperscript{2}Center of Quantitative Biology, Peking University}\\
{\small \textsuperscript{3}School of Psychological and Cognitive Sciences, Key Laboratory of Machine Perception}\\
{\small (Ministry of Education), Peking University}\\[2pt]
{\small \textsuperscript{$\dagger$}Equal contribution.\quad \textsuperscript{*}Corresponding author: Si Wu (\texttt{siwu@pku.edu.cn}).}\\[3pt]
{\small Project page: \href{https://latent-skills-hwm.github.io/}{\texttt{latent-skills-hwm.github.io}}}%
}

\begin{document}
\maketitle
\input{Secs/0_abstract}    
\input{Secs/1_intro}
\input{Secs/2_related_work}
\input{Secs/3_methods}
\input{Secs/4_results}
\input{Secs/5_discussions}





{
    \small
    \bibliographystyle{ieeenat_fullname}
    \bibliography{main}
}

\input{Secs/X_suppl}

\end{document}

%% file: preamble.tex
\usepackage{microtype}



%% file: Secs/0_abstract.tex
\begin{abstract}
Skills provide reusable behavioral templates that humans draw on to guide their behavior while adapting their movements to different contexts.
Learning such skills from videos without action labels remains challenging because latent actions capture local visual transitions, while task instructions describe goals over longer time horizons.
Existing approaches often require action labels or learn skills without jointly grounding them in language and action dynamics. 
We introduce a latent skill model that aligns a bottom-up encoder of video-derived latent action sequences with a top-down policy conditioned on instructions. 
This alignment jointly learns instruction-aligned latent skills and variable-length segmentation.  
We integrate the learned policy with a latent action world model to build \textbf{WISH}, a hierarchical \textbf{W}orld model with \textbf{I}nstruction-aligned latent \textbf{S}kills for \textbf{H}ierarchical generation of videos through instructions, skills, and latent actions.
Experiments on human and robot manipulation datasets show that \textbf{WISH} enables skill-controlled and language-conditioned generation, improves human-to-robot video transfer, and yields stronger downstream policies on held-out datasets. 
These results suggest that latent skills bridge language and detailed dynamics, enabling temporally extended, transferable control of world-model generation.
\end{abstract}

%% file: Secs/1_intro.tex
\section{Introduction}
\label{sec:intro}

Humans can extract recurring patterns from observed movements and retain them in memory as reusable templates, or \emph{schemas}~\cite{mattar2005motor, buchanan2011generalization,schmidt1975schema}.
When performing a familiar task in a new setting, people can draw on a schema to guide their behavior while adapting individual movements to the situation~\cite{apvsvalka2018observing, sun2026motor, shadmehr1994adaptive}.
This ability to reuse the structure of a behavior across different contexts provides an appealing perspective on skill learning in embodied AI~\cite{sutton1999between}.

For an embodied agent, language instructions and low-level actions describe behavior at different levels of abstraction.
An instruction expresses the intended goal and may specify how multiple behaviors should be composed, whereas low-level actions specify the controls applied at individual time steps.
\emph{Skills} provide an intermediate representation between these levels~\cite{sutton1999between, sharma2022skill}.
A skill captures a temporally extended behavior that can be selected according to an instruction and realized through different action sequences in different contexts~\cite{lynch2020learning, brohan2023can}.
Such an abstraction offers a basis for hierarchical generation and planning, linking task intent with the dynamics required to carry it out.

Learning this hierarchy from video presents a challenge.
Language describes what should be achieved, while the video records how the scene changes over time.
Latent action models provide a way to connect visual dynamics with action-like representations by inferring latent actions from videos without ground-truth control labels~\cite{bruceGenieGenerativeInteractive2024, yeLatentActionPretraining2024, bu2025univla}.
These representations can capture short-term changes across scenes and embodiments, conditioning world models on the inferred dynamics~\cite{garrido2026learning, gao2025adaworld, gao2026dreamdojo}.
However, a latent action typically describes a local transition, leaving the temporal organization of a complete behavior to be modeled across a sequence of such transitions.
Representations inferred from the endpoints of a longer interval also leave the intermediate dynamics underdetermined~\cite{kimUniSkillImitatingHuman2025, chenVillaXEnhancingLatent2025}.
This motivates learning a higher-level representation from sequences of latent actions, so that a temporally extended behavior can be controlled as a unit while retaining its underlying dynamics.

Many skill-learning methods compress action-labeled trajectories into temporally extended representations~\cite{pertsch2021spirl}.
Language-conditioned approaches further connect skills to task instructions and behavior, but rely on ground-truth actions to train the skill representation or policy~\cite{gargLISALearningInterpretable2022,lee2026boost}.
Action-free approaches can instead learn skills from visual dynamics~\cite{xu2023xskill,kim2026hierarchical,kimUniSkillImitatingHuman2025,fangLearningSkillsActionFree2025}.
Some subsequently train a language-conditioned predictor over the learned skills~\cite{kim2026hierarchical,kimUniSkillImitatingHuman2025,fangLearningSkillsActionFree2025}, while the skill discovery stage itself is driven by motion and receives no explicit language signal.
This leaves open how to jointly learn latent skills grounded in language and temporally extended action dynamics directly from unlabeled videos.

These observations motivate two questions:
\begin{enumerate}
    \item \emph{How can we learn instruction-aligned latent skills from latent actions inferred from action-free videos?}
    \item \emph{How can these skills support a hierarchical world model that generates visual dynamics from language through latent actions?}
\end{enumerate}

In this work, we address the first question by introducing a latent skill model that aligns a \emph{bottom-up} encoder of video-derived latent action sequences with a \emph{top-down} policy conditioned on the instruction and observation history.
Latent skills provide a compact abstraction of spatiotemporal dynamics. As an intermediate representation between language instructions and low-level actions, they encode task-relevant goals while retaining the essential information needed to execute a class of actions.
A low-level policy uses the latent skill and compressed observation to reconstruct the corresponding latent-action sequence.

Then, we propose \emph{WISH} (\textbf{W}orld Models with \textbf{I}nstruction-aligned Latent \textbf{S}kills for \textbf{H}ierarchical Generation), a hierarchical world model that integrates the latent skill model with a latent action world model to form a hierarchy from language instructions to skills, latent actions, and video.
Given an instruction and an initial frame, the high-level policy predicts a latent skill, which the low-level policy uses to predict a latent action. The world model then predicts the next observation and feeds it back to both policies for autoregressive generation.
This formulation makes skills an intermediate interface for language-conditioned generation and provides a way to study behavior at both the skill and action timescales.

We evaluate \emph{WISH} on human and robot manipulation datasets.
Our evaluation covers skill-conditioned video generation, language-conditioned hierarchical generation, skill transfer, downstream policy learning, and skill analysis.
We compare against latent-action-based~\cite{kim2026hierarchical} and action-based~\cite{lee2026boost,liang2024skilldiffuser} skill-learning baselines, and evaluate the effects of joint bottom-up and top-down learning and learning from latent actions through ablations.
Collectively, our results demonstrate that our latent skills can bridge the gap between language and latent action, providing a foundation for hierarchical generation and planning.

Our contributions are summarized as follows:
\begin{enumerate}
    \item We propose a latent skill model that jointly learns skill representations and segmentation from videos paired with task instructions, aligning bottom-up latent-action encodings with top-down language-conditioned predictions without action labels.
    \item We develop a hierarchical world model \emph{WISH} that generates videos from language by predicting skills and expanding them into latent-action sequences.
    \item We evaluate skill- and language-conditioned generation, skill transfer, skill analysis, and downstream policy learning across human and robot manipulation datasets.
\end{enumerate}

%% file: Secs/2_related_work.tex
\section{Related Work}
\label{sec:related_work}

\paragraph{Unsupervised Skill Learning.}
\label{subsec:unsupervised_skill_learning}
Skills represent temporally extended behaviors for hierarchical decision making~\cite{sutton1999between}. Unsupervised methods discover skills through interaction~\cite{sharmaDynamicsAwareUnsupervisedDiscovery2020a,laskin2022cic} or learn them from action-labeled trajectories~\cite{ajay2021opal,pertsch2021spirl,meteQueSTSelfSupervisedSkill2024,zheng2024prise}. Language-conditioned methods relate skills to instructions but commonly require action-labeled demonstrations~\cite{gargLISALearningInterpretable2022,lee2026boost,liang2024skilldiffuser}. Action-free methods learn skills from visual dynamics, often over fixed temporal spans~\cite{xu2023xskill,kimUniSkillImitatingHuman2025,fangLearningSkillsActionFree2025}; some learn skills from motion before training an instruction-conditioned predictor~\cite{kim2026hierarchical,kimUniSkillImitatingHuman2025,fangLearningSkillsActionFree2025}. In contrast, \emph{WISH} jointly aligns language-conditioned skill predictions with video-derived latent actions, learning latent skills and segmentation without action labels.

\paragraph{Hierarchical World Models.}
\label{subsec:hierarchical_world_models}
Hierarchical world models represent dynamics across temporal scales to support long-horizon prediction and planning.
Hierarchical video models learn latent representations at different rates or temporal boundaries~\cite{saxena2021clockwork,kim2019variational, zhang2026structure}, while model-based approaches learn hierarchies for planning and control~\cite{hafner2022director,freedLearningTemporallyAbstractWorld2023}.
HWM plans across temporal horizons in a shared latent space, whereas H-JEPA learns distinct representations at each level~\cite{zhangHierarchicalPlanningLatent2026,zhangHJEPAEndtoEndLearning2026}. 

%% file: Secs/3_methods.tex
\section{Methods}
\label{sec:methods}

In this section, we propose a latent skill model that learns temporally extended skills from videos paired with task instructions, and use it to build \emph{WISH}, a hierarchical world model that generates videos from language using the learned latent skills.
The latent skill model jointly learns a language-aligned skill representation and dynamic segmentation by aligning bottom-up latent-action encodings with top-down language-conditioned skill predictions.
\emph{WISH} combines the latent skill model with a downstream latent action world model to generate video through a hierarchy of language-conditioned latent skills and latent actions.

\begin{figure*}[t]
    \centering
    \includegraphics[width=0.9\textwidth]{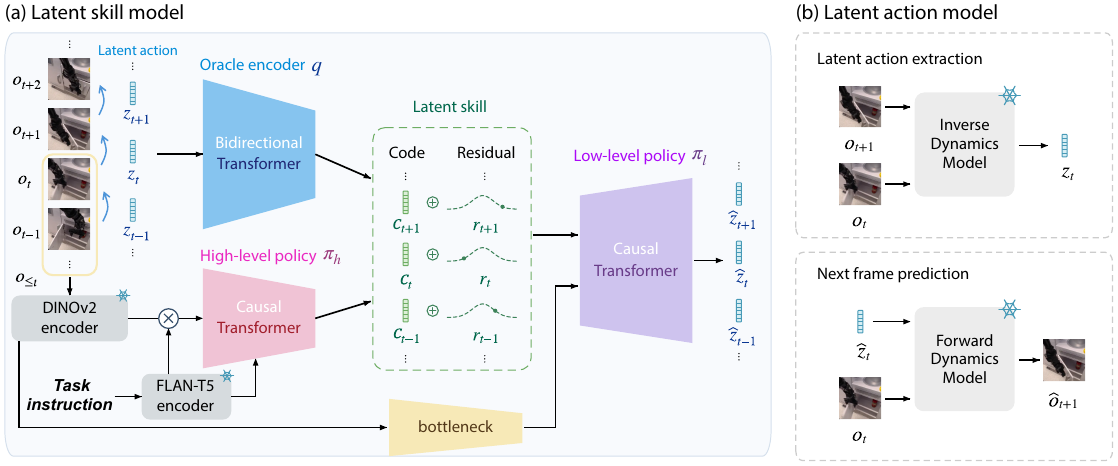}
    \caption{\textbf{Overview of the latent skill model.} (a) The oracle encoder $q$ infers skills from latent actions, while the high-level policy $\pi_h$ predicts skills from past visual states and a task instruction. A shared low-level policy $\pi_l$ reconstructs latent actions from either pathway. (b) A frozen latent action model extracts latent actions with its inverse dynamics model and predicts future states with its forward dynamics model. Snowflakes denote frozen components.}
    \label{fig:model}
    \vspace{-4pt}
\end{figure*}

\paragraph{Latent action extraction.}
Given a video $o_{0:T}$ and a task instruction $\ell$, we learn latent skills from the latent actions of a frozen pretrained latent action world model.
We use DiLA~\cite{zhang2026dila} to extract $z_{0:T-1}$ from a video clip, where $z_t\in\mathbb{R}^{d_a}$  ($d_a=64$) represents the transition from $o_t$ to $o_{t+1}$.
As shown in Fig.~\ref{fig:model}(b), the inverse dynamics model infers $z_t$ from consecutive frames $o_t$ and $o_{t+1}$. The forward dynamics model then predicts $o_{t+1}$ from $o_t$ and $z_t$, providing the training signal for the latent action model.
To capture behavior over longer time spans, the latent skill model learns skills from sequences of these local transitions.

\subsection{Latent skill model}
\label{subsec:LSM}
As illustrated in Fig.~\ref{fig:model}(a), an oracle encoder $q$ summarizes a latent-action sequence using bidirectional context, while a high-level policy $\pi_h$ predicts skills from the instruction and observation history. Both pathways share a discrete codebook and a continuous residual space. Their representations are jointly aligned and passed, together with compressed observation features, to a shared low-level policy $\pi_l$ that reconstructs the latent action sequence.
Reconstruction encourages the skills to retain the dynamics of the underlying transitions, while alignment between the pathways makes these skills intent-focused.

\paragraph{Bottom-up pathway: oracle encoder $q$.}
The oracle encoder applies a bidirectional Transformer to the full latent action sequence and produces a feature at each time step:
\begin{equation}
 h_t^q = q(z_{0:T-1})_t.
\end{equation}
By attending to past and future latent actions within the training window, $q$ can encode cues about where a behavior continues or changes. When these features are quantized~\cite{van2017neural}, a change in the discrete skill code marks a segment boundary. We call $q$ an oracle because it uses future latent actions that are unavailable during rollout.

\paragraph{Top-down pathway: high-level policy $\pi_h$.}
The high-level policy predicts skill features from the observation history and task instruction. We use frozen DINOv2~\cite{oquab2023dinov2} and FLAN-T5~\cite{chung2024scaling} encoders to encode the observations as visual features $v_{\leq t}$ and the instruction as language tokens $e_\ell$, respectively.
In order to better align the language and visual tokens, we add four attention-pooled language slots as scaled offsets to four learnable pooling queries~\cite{lee2019set}.
For each frame, we project the visual features and apply task-conditioned attention pooling to obtain four 256-dimensional visual tokens, $\bar v_t=P(v_t,e_\ell)$. 
The causal Transformer integrates the pooled features over time to produce the skill feature:
\begin{equation}
h_t^\pi = \pi_h(\bar v_{\leq t}, e_\ell)_t.
\end{equation}
Causal attention restricts the prediction at time $t$ to observations through $o_t$. The instruction supplies a task-level intent signal across the sequence. Alignment with the oracle features helps the policy assign a consistent discrete code to consecutive transitions that realize the same behavior.

\begin{figure*}[t]
    \centering
    \includegraphics[width=.9\linewidth]{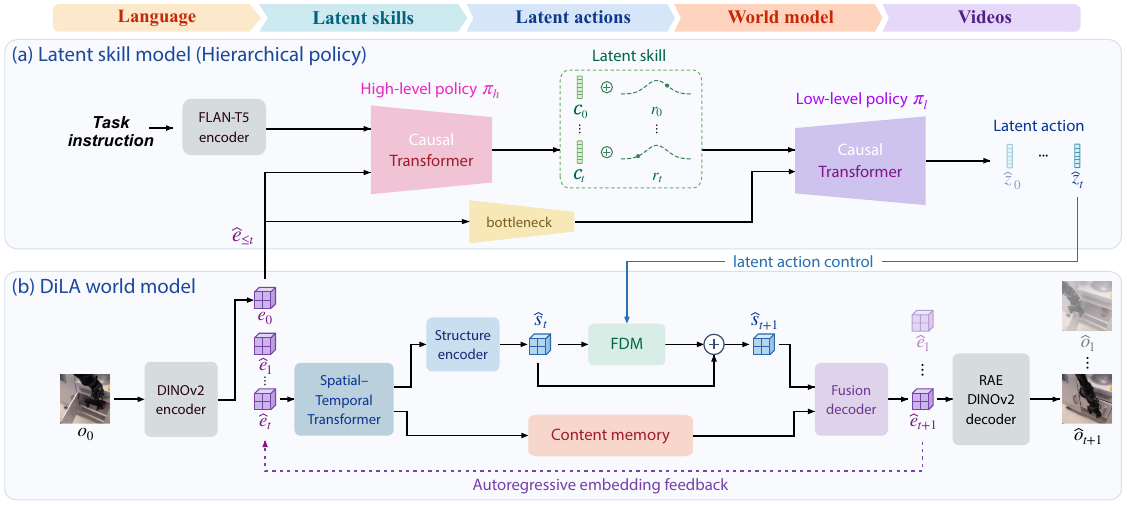}
    \caption{\textbf{Overview of \emph{WISH}.} (a) The high-level policy $\pi_h$ predicts a latent skill from the instruction and observation history. The low-level policy $\pi_l$ combines the skill with compressed observation features to predict a latent action. (b) DiLA's forward dynamics model updates the scene structure conditioned on the latent action. DiLA fuses the updated structure with content memory to predict the next visual embedding. The embedding is decoded into a video frame and fed back for the next rollout step.}
    \label{fig:hwm}
    \vspace{-4pt}
\end{figure*}

\paragraph{Latent skill representation.}
Let $C=\{c_1,\ldots,c_K\}$ be a shared codebook. For each pathway $b\in\{q,\pi\}$, we normalize its projected feature $h_t^b$ and select the nearest code:
\begin{equation}
 k_t^b=\arg\min_k\|h_t^b-c_k\|_2^2.
\end{equation}
The hard assignment uses a straight-through estimator~\cite{bengio2013estimating}. The code represents a shared discrete component, and a continuous residual permits variation within a code. Given $h_t^b - c_{k_t^b}$, the residual network predicts an 8-dimensional diagonal Gaussian with mean $\mu_t^b$ and standard deviation $\sigma_t^b$~\cite{kingma2013auto}. We project the sampled coordinate and bound its norm to obtain the residual $r_t^b$, which we add to the code to form the skill supplied to the low-level policy:
\begin{equation}
 r_t^b=\rho\frac{W(\mu_t^b+\sigma_t^b\odot\epsilon)}
 {\sqrt{1+\|W(\mu_t^b+\sigma_t^b\odot\epsilon)\|_2^2}},
 \quad u_t^b=c_{k_t^b}+r_t^b,
\end{equation}
where $\rho$ bounds the residual norm. 
We sample $\epsilon\sim\mathcal N(0,I)$ during training and set $\epsilon=0$ at inference.
Codebook vectors are updated using exponential moving averages of features from both pathways, with dead-code revival~\cite{razavi2019generating}.


Although the model predicts a skill at every time step, consecutive steps can share the same discrete code. Each maximal run of the same code forms a skill segment; a code change starts a new segment. This yields variable-length segments without an explicit boundary or termination predictor, while the continuous residual may vary within a segment. 
We set $K=10$ as the maximum codebook size.

\paragraph{Low-level policy.}
The shared low-level policy reconstructs each latent action from the skill and observation histories:
\begin{equation}
 \hat z_t^b=\pi_l(\tilde v_{\leq t},u_{\leq t}^b)_t,\qquad b\in\{q,\pi\}.
\end{equation}
A causal Transformer shared across both pathways takes the skill and compressed observation histories as separate tokens.
Conditioning on observations allows a skill to be realized differently according to the current scene and execution stage.
With unrestricted visual features, the policy could learn an observation-only behavior-cloning shortcut and ignore the skill~\cite{goyal2019reinforcement,rao2021learning,guptaLearningParameterizedSkills2025}.
We therefore use a gated bottleneck to compress each frame's DINOv2 tokens into a 32-dimensional cue $\tilde v_t$ for execution progress.

\begin{figure*}[t]
    \centering
    \includegraphics[width=0.9\linewidth]{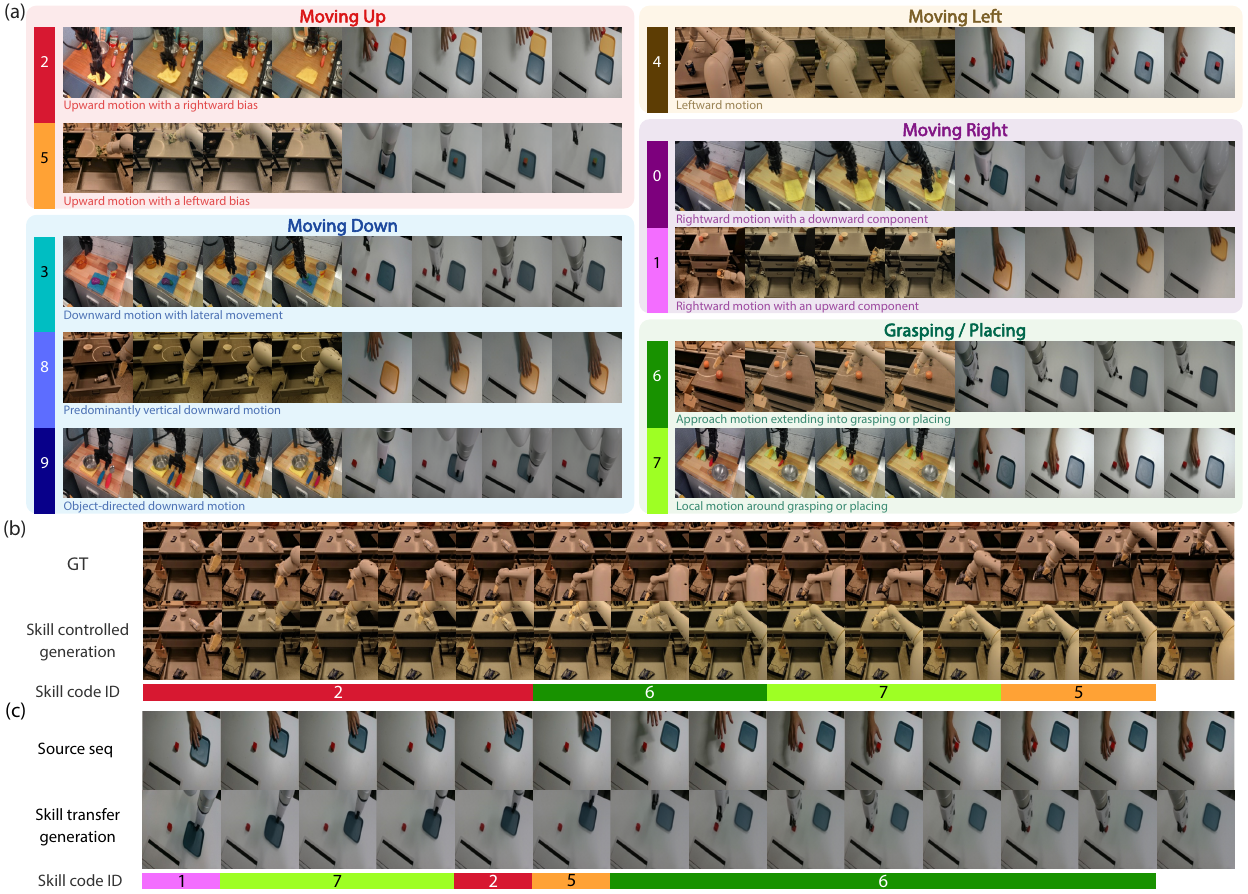}
    \caption{\textbf{Latent skill code semantics and controlled generation.} (a) \textbf{Latent skill code semantics.} Each sequence is generated by applying the indicated code to our hierarchical world model, illustrating the code's primary meaning. (b) \textbf{Latent skill control for task execution.} By switching latent skill codes during generation, the model can perform a task different from that in the source sequence. (c) \textbf{Cross-embodiment transfer.} Latent skills extracted from a human source sequence are applied to a robot target scene. }
    \label{fig:code_seman}
    \vspace{-4pt}
\end{figure*}

\paragraph{Joint training objective.}
We supervise both pathways by reconstructing latent actions using mean-squared error and a cosine-distance term. Denoting the average over valid time steps by $\mathbb E_t$, the reconstruction objective is
\begin{equation}
 \mathcal L_{\mathrm{rec}}=\frac{1}{2}\sum_{b\in\{q,\pi\}}\mathbb E_t\!\left[\frac{\|\hat z_t^b-z_t\|_2^2}{d_a}+\lambda_{\mathrm{cos}}\bigl(1-\cos(\hat z_t^b,z_t)\bigr)\right].
\end{equation}
For each pathway $b$, the soft code distribution is $p_t^b(k)\propto\exp(-\|h_t^b-c_k\|_2^2/\tau)$, normalized over all codes at temperature $\tau$. To semantically align these pathways, we align these distributions and their normalized pre-quantization features:
\begin{equation}
 \mathcal L_{\mathrm{align}}=\lambda_{\mathrm{code}}\mathbb E_t D_{\mathrm{KL}}(p_t^q\|p_t^\pi) + \lambda_{\mathrm{feat}}
 \mathbb E_t\|h_t^q-h_t^\pi\|_2^2.
\end{equation}
We align the residual Gaussians using the squared Wasserstein distance, averaged over their coordinate dimensions:
\begin{equation}
 \mathcal L_{\mathrm{res}}=\mathbb E_t\frac{\|\mu_t^q-\mu_t^\pi\|_2^2+\|\sigma_t^q-\sigma_t^\pi\|_2^2}{d_r}.
\end{equation}
A Gaussian prior penalty $\mathcal L_{\mathrm{prior}}$ regularizes the residual distributions, and $\mathcal L_{\mathrm{commit}}$ encourages the features to remain near their selected codes. The complete loss is
\begin{equation}
\begin{split}
 \mathcal L={}&\lambda_{\mathrm{rec}}\mathcal L_{\mathrm{rec}}+\mathcal L_{\mathrm{align}}
 +\lambda_{\mathrm{res}}\mathcal L_{\mathrm{res}}\\
 &+\lambda_{\mathrm{prior}}\mathcal L_{\mathrm{prior}}
 +\lambda_{\mathrm{commit}}\mathcal L_{\mathrm{commit}}.
\end{split}
\end{equation}

Both pathways receive gradients from the current-step alignment and reconstruction losses. Codebook updates and dead-code revival use equally weighted features from both pathways, allowing action-derived information and causal, task-conditioned predictions to jointly shape the skill space.

\paragraph{Training protocols.}
We train the latent skill model for 25k steps with AdamW (learning rate $10^{-4}$, global batch size 192) on three NVIDIA A100 GPUs. Each 16-frame clip provides 15 latent-action targets from frozen DiLA. Architecture and training details are in Supp.~\ref{suppl:implementation}.

\subsection{Hierarchical world model}
\label{subsec:Hierarchical_WM}

Our hierarchical world model, \emph{WISH}, organizes dynamics across levels of abstraction, using latent skills to bridge language instructions and sequences of one-step latent actions.
As shown in Fig.~\ref{fig:hwm}, \emph{WISH} combines the hierarchical policy learned by the latent skill model with the latent action world model DiLA.
Given an initial observation and a task instruction, the high-level policy $\pi_h$ predicts a sequence of skills, and the low-level policy $\pi_l$ unfolds them into latent actions that condition DiLA's video generation.
The predicted observation embeddings are fed back into the model to continue the rollout.
For direct skill control, we can replace the predicted discrete code $k_t$ at selected steps and combine the chosen code with its continuous residual.
Holding a code over multiple steps guides a temporally extended behavior.

Complementing the abstraction of latent-action sequences into skills described in Sec.~\ref{subsec:LSM}, generation progressively binds these abstractions to the evolving state. At the skill level, $\pi_h$ combines the instruction with observation history to select a skill  suited to the current task state. At the action level, $\pi_l$ combines the skill with compressed observation features to decode latent actions for the current scene and execution stage. The same skill code can thus produce different action sequences across scenes and embodiments while retaining a shared behavioral intent. At the visual level, DiLA separates scene content from structure and fuses its content memory with the structure predicted under the latent action to generate the next observation. State information thus helps instantiate the abstract behavior at each stage, from a task instruction to scene-specific visual dynamics.

%% file: Secs/4_results.tex
\section{Experiments}
\label{sec:results}

\begin{figure*}[t]
    \centering
    \includegraphics[width=0.9\linewidth]{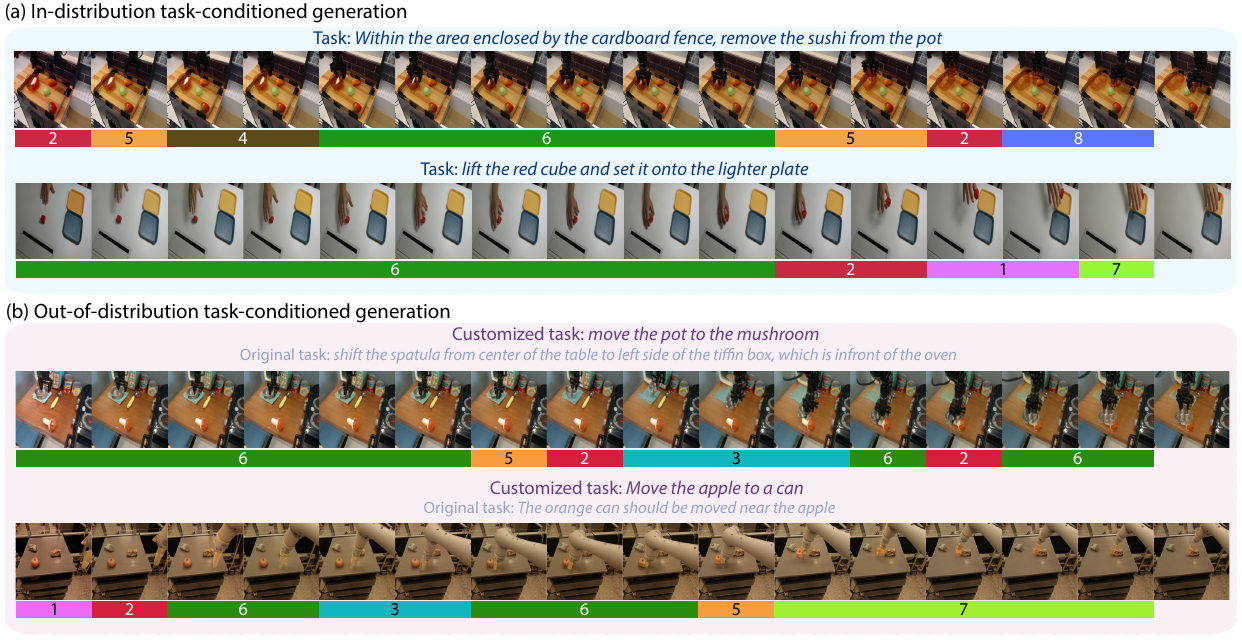}
    \caption{\textbf{Language-conditioned hierarchical generation.} (a) \textbf{Dataset tasks.} Given an initial frame and a dataset task instruction, the model predicts skills and latent actions to generate an image sequence. (b) \textbf{User-specified tasks.} The model also generates plausible sequences from an initial frame and a user-specified task instruction. For the scenes shown, the dataset contains no semantically equivalent task under the same layout, and the user instructions differ in style from those in the training dataset.}
    \label{fig:task_gen}
    \vspace{-4pt}
\end{figure*}

In this section, we first describe the experimental setup (Sec.~\ref{subsec:exp_setup}).
We then show that the learned latent skills control world-model generation and support a language-conditioned hierarchical world model (Sec.~\ref{subsec:skill_hierarchical}).
Next, we quantitatively evaluate the model, including baselines and ablation studies (Sec.~\ref{subsec:quantitative_results}), and analyze the learned skill representations (Sec.~\ref{subsec:latent_skills_analysis}).
Finally, we compare our skill representation with the baselines on policy learning (Sec.~\ref{subsec:policy_learning}).

\subsection{Experimental setup}
\label{subsec:exp_setup}

\paragraph{\textbf{Datasets and metrics.}}
We train on RT-1~\cite{brohan2022rt}, BridgeData V2~\cite{walke2023bridgedata}, and Human2Robot~\cite{xie2025human2robot}, which cover robot and human manipulation across different domains.
LIBERO~\cite{liu2023libero} is held out to evaluate the out-of-distribution generalization of skill-conditioned policy learning.
Because language instructions differ substantially across datasets, we augment them to diversify task instructions and improve generalization to user-specified commands (Supp.~\ref{suppl:datasets_language}).
We evaluate generated videos using LPIPS~\cite{zhang2018unreasonable} for frame-level perceptual similarity; ECS~\cite{sunVideoCreationDemonstration2024} for the cosine similarity between I3D features of paired generated and ground-truth robot videos; and FVD~\cite{unterthinerAccurateGenerativeModels2019} for distribution-level video fidelity.

\paragraph{\textbf{Baselines.}}
We focus on latent skills for world models, learning latent skills from videos with instructions. 
HiLAM~\cite{kim2026hierarchical} most closely matches this setting and is our primary baseline. Instead of using UniSkill~\cite{kimUniSkillImitatingHuman2025}, we re-train HiLAM using latent actions extracted from DiLA.
Most other skill-learning methods compress action sequences with an autoencoder and do not include a world model, so we evaluate them only on skill representation and skill-conditioned policy learning, using BooST~\cite{lee2026boost}, SkillDiffuser~\cite{liang2024skilldiffuser}, and an ablation that learns our latent skills from ground-truth actions as the representatives (Supp.~\ref{suppl:implementation}).

\subsection{Latent skills for hierarchical world model}
\label{subsec:skill_hierarchical}

\paragraph{\textbf{Latent skill code semantic.}}


\textit{WISH} learns 10 latent skill codes that are shared across all datasets. We observe that all these codes capture temporally extended behavioral patterns and emerge with some shared semantics across datasets. Figure~\ref{fig:code_seman}(a) illustrates the primary meaning of each latent skill code. Each sequence is generated from an initial observation by applying the indicated code $c_k$ together with the last real residual $r$ over a period of time. The resulting temporal abstractions can coarsely correspond to action concepts familiar to humans, such as moving up, down, left, or right, and grasping or placing. However, the semantics of each skill code cannot be precisely described in words, which is also our motivation for learning latent skill representations. 

A fixed latent skill can induce a sequence of different latent actions as the observation changes, varying their direction, magnitude, or specific behavior, and can stop when the movement would go beyond the valid range. This differs from applying a fixed latent action, which produces similar local changes under different observations.

\paragraph{\textbf{Latent skill-conditioned generation.}}



Latent skills with meaningful semantics provide an intuitive way to control generation in \emph{WISH}. Skill codes can be sampled from the learned codebook and combined into a user-specified sequence, allowing the model to compose extended behaviors for new tasks. As shown in Fig.~\ref{fig:code_seman}(b), we apply a selected code $c_k$ over a period of time and switch to another code at a chosen moment. The resulting behavior sequence completes a task different from the one in the source sequence, illustrating skill-level compositional generalization.

Each skill code acts as a high-level control that guides behavior over multiple time steps, while the low-level policy adapts the corresponding latent actions to the evolving observation. A language instruction specifies the task goal, and a user-specified code sequence also controls how the task is carried out. Latent skills thus provide an intermediate level of control between language instructions and latent actions.

\paragraph{\textbf{Latent skill level transfer.}}
We extract a latent skill sequence from a human video and apply it to a robot scene. Given the transferred latent skills and the robot's initial state, the low-level policy $\pi_l$ predicts latent actions that drive the world model to generate robot motion, enabling cross-embodiment transfer.
As shown in Fig.~\ref{fig:code_seman}(c), the robot in the generated target sequence follows a movement trajectory similar to that of the human hand in the source sequence.

\paragraph{\textbf{Language-conditioned hierarchical generation.}}

Given a language instruction and an initial frame, \textit{WISH} generates a video through an intermediate latent skill sequence, offering an interpretable trace of the generated behavior (Fig.~\ref{fig:task_gen}(a)).

The model also generates plausible videos for user-specified tasks (Fig.~\ref{fig:task_gen}(b)), which are not present in the dataset for the corresponding scene and layout. These tasks go beyond simple directional movements and can describe relationships between objects, such as moving one object near another. The diversity of training tasks provides a foundation for generalization to user-specified tasks. Additional qualitative results are provided in Supp.~\ref{suppl:additional_results}.

\subsection{Quantitative results}
\label{subsec:quantitative_results}

\paragraph{\textbf{Ablation studies.}}
We conduct ablation studies on two aspects of our method.
First, we examine the effect of joint top-down and bottom-up learning of latent skills.
The only-$q$ variant learns skills solely through the latent-action autoencoder, whereas the only-$\pi$ variant learns skills solely from the hierarchical policy.
Second, we study the effect of learning skills from latent action sequences rather than ground-truth action sequences.
In the \emph{Action} variant, we replace the skill model's input with ground-truth action sequences and retrain it (Supp.~\ref{suppl:implementation}).
In the following experiments, we evaluate these ablations on generation, skill representation, and downstream policy performance.
\vspace{-0.1cm}

\paragraph{\textbf{Cross-embodiment latent skill transfer}}
\label{subsec:skills_transfer}


\begin{table}[t]
    \centering
    \caption{\textbf{Human-to-robot latent skill transfer.} Results on the Human2Robot test set. $q$ means we use the oracle encoder for latent skill extraction.}
    \label{tab:skill_transfer}
    \fontsize{9}{11}\selectfont
    \setlength{\tabcolsep}{2pt}
    \renewcommand{\arraystretch}{1.3}
    \def\resultcell#1#2{\mbox{#1{\normalfont\fontsize{6.5}{7}\selectfont\textpm{}#2}}}
    \begin{tabular}{@{}lccc@{}}
        \hline
        Model & LPIPS $\downarrow$ & ECS $\uparrow$ & FVD $\downarrow$ \\
        \hline
        \textit{WISH} $q$ & {\bfseries \resultcell{0.2159}{0.0034}} & {\bfseries \resultcell{0.8920}{0.0034}} & {\bfseries \resultcell{210.07}{12.08}} \\
        Only $q$ \emph{abl.} & \resultcell{0.2269}{0.0042} & \resultcell{0.8857}{0.0036} & \resultcell{222.37}{14.30} \\
        Direct LA \emph{abl.} & \resultcell{0.2280}{0.0035} & \resultcell{0.8773}{0.0038} & \resultcell{252.01}{13.20} \\
        HiLAM $q$ & \resultcell{0.2248}{0.0053} & \resultcell{0.8715}{0.0053} & \resultcell{302.42}{18.78} \\
        \hline
    \end{tabular}
    \vspace{-4pt}
\end{table}

We evaluate cross-embodiment transfer on Human2Robot, where each robot sequence is paired with a human demonstration that the robot follows. We use the oracle encoder $q$ to infer latent skills from the human demonstration and compare the generated robot videos with their paired real robot videos.

As shown in Table~\ref{tab:skill_transfer}, \emph{WISH} achieves the best results across LPIPS, ECS, and FVD. The improvement over only-$q$ highlights the benefit of joint bottom-up and top-down learning. In only-$q$, the reconstruction objective can favor detailed latent-action encoding at the expense of temporal abstraction, limiting transfer across embodiments. The improvement over direct DiLA latent-action transfer further supports the advantage of a higher-level skill abstraction for cross-domain transfer. \emph{WISH} also outperforms HiLAM in transfer quality. Both methods use DiLA to generate videos from their predicted latent actions, suggesting that this gap largely reflects differences in their learned skill abstractions.

\paragraph{\textbf{Task-conditioned hierarchical generation}}
\label{subsec:task_gen_quantitative}

\begin{table}[t]
    \centering
    \caption{\textbf{Task-conditioned hierarchical generation.} Results on the RT-1, BridgeData V2, and Human2Robot test sets.}
    \label{tab:task_generation}
    \fontsize{8}{11}\selectfont
    \setlength{\tabcolsep}{0.4pt}
    \renewcommand{\arraystretch}{1.3}
    \def\resultcell#1#2{\mbox{#1{\normalfont\fontsize{5.5}{7}\selectfont\textpm{}#2}}}
    \begin{tabular}{@{}lcccc@{}}
        \hline
        & \multicolumn{2}{c}{Best-Goal} & \multicolumn{2}{c}{OE-DTW} \\
        Model & LPIPS $\downarrow$ & ECS $\uparrow$ & LPIPS $\downarrow$ & ECS $\uparrow$ \\
        \hline
        \textit{WISH} & {\bfseries \resultcell{0.25214}{0.00118}} & {\bfseries \resultcell{0.84931}{0.00098}} & {\bfseries \resultcell{0.22598}{0.00080}} & {\bfseries \resultcell{0.84247}{0.00092}} \\
        Only $\pi$ \emph{abl.} & \resultcell{0.25646}{0.00119} & \resultcell{0.84253}{0.00101} & \resultcell{0.23105}{0.00086} & \resultcell{0.83288}{0.00099} \\
        LA policy & \resultcell{0.25432}{0.00112} & \resultcell{0.84785}{0.00095} & \resultcell{0.23097}{0.00081} & \resultcell{0.83849}{0.00094} \\
        HiLAM & \resultcell{0.27026}{0.00125} & \resultcell{0.82524}{0.00107} & \resultcell{0.23731}{0.00081} & \resultcell{0.82090}{0.00099} \\
        \hline
    \end{tabular}
    \vspace{-7pt}
\end{table}

We evaluate task-conditioned generation on 1,643 task groups from the RT-1, BridgeData V2, and Human2Robot test sets. Most rollouts contain 32 frames, with a higher generation limit for longer reference sequences. Best-Goal compares the closest generated frame with the final reference frame~\cite{wiedemerVideoModelsAre2025,kimDexterousWorldModels2025}, while open-end dynamic time warping (OE-DTW) aligns the full reference sequence with a generated prefix to account for differences in execution speed~\cite{tormeneMatchingIncompleteTime2009,xuExpertGenScalableSimtoReal2026}. We report LPIPS and ECS for both metrics.

As shown in Table~\ref{tab:task_generation}, \emph{WISH} achieves the best results across all four metrics. Both only-$\pi$ and the latent action policy learn to predict latent actions from the instruction and observation history through a behavior-cloning objective. Although only-$\pi$ introduces an intermediate vector-quantized representation, it lacks the bottom-up encoding of latent-action sequences that helps organize transitions into skills. This can make it difficult to learn meaningful skill codes and segmentation, encouraging reliance on common action patterns rather than instruction semantics and leading to similar dynamics across generated videos. The improvement over these baselines supports the value of jointly aligning action-derived skills with instruction-aligned predictions. \emph{WISH} also outperforms HiLAM, supporting the effectiveness of our latent skill model for hierarchical generation. More evaluation details are provided in Supp.~\ref{suppl:evaluation_protocols}.

\subsection{Latent skills analysis}
\label{subsec:latent_skills_analysis}

\begin{figure}[t]
    \centering
    \includegraphics[width=0.85\linewidth]{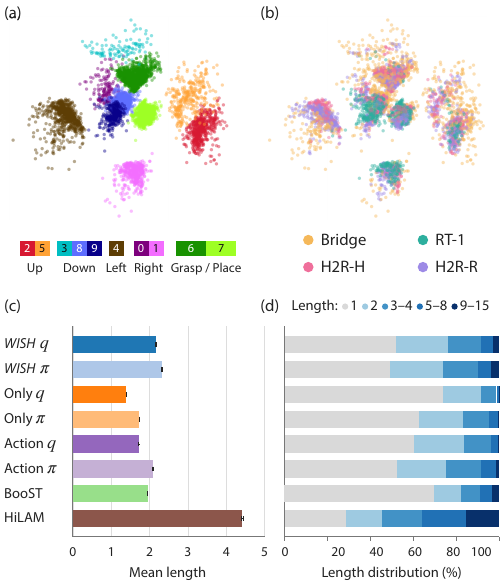}
    \caption{\textbf{Analysis of latent skills.}
    \textbf{Latent skill manifold:} Three-dimensional PCA of latent skill representations. Points are colored by (a) latent skill codes and (b) datasets.
    \textbf{Latent skill length:} (c) Mean length of skill segments across \textit{WISH}, ablations, and baselines; error bars indicate standard error. (d) Length distributions. For both panels, window weights are normalized within each episode, and segments are counted using these weights.}
    \label{fig:skill_ana}
    \vspace{-7pt}
\end{figure}

\paragraph{\textbf{Latent skill manifold.}}
PCA projects 64-dimensional latent skill representations into 3D, revealing distinct clusters by code (Fig.~\ref{fig:skill_ana}(a)), with spatial relationships broadly consistent with their behavioral meanings (Fig.~\ref{fig:code_seman}(a)). The two moving-up codes are close, as are code 0 (moving down and right) and the three moving-down codes. The grasping and placing cluster is close to the moving-down clusters, consistent with these behaviors often involving movement toward a lower position. Each cluster contains representations from all datasets, although their distributions differ, with no dataset-specific code collapse observed here (Fig.~\ref{fig:skill_ana}(b)).
\vspace{-0.1cm}
\paragraph{\textbf{Latent skill segmentation.}}
Consecutive time steps assigned the same code form a latent skill segment. Longer segments, together with accurate latent-action reconstruction, indicate that skills capture useful dynamics over extended periods. As shown in Fig.~\ref{fig:skill_ana}(c), \emph{WISH}'s $\pi$ pathway produces longer segments than the ablations. In only-$q$ and only-$\pi$, reconstruction can favor frequent code switching, while joint learning also encourages skills to remain predictable from task intent. This difference in segmentation may help explain the lower quantitative performance of the single-pathway ablations. \emph{WISH} also produces longer segments than the \emph{Action} ablation, suggesting that latent actions may provide a better basis for temporal abstraction across datasets. BooST produces shorter segments, possibly because its skill representation incorporates ground-truth actions. HiLAM produces longer segments but performs worse on the quantitative tasks (Tables~\ref{tab:skill_transfer} and~\ref{tab:task_generation}). One possible explanation is that overly long skills retain less detail for decoding latent actions. Apart from HiLAM, \emph{WISH}'s $\pi$ pathway has the lowest proportion of single-step skills (Fig.~\ref{fig:skill_ana}(d)).
\vspace{-0.1cm}
\paragraph{\textbf{Sensitivity analysis.}}

The quality of learned latent skills depends on the balance between alignment and decoding losses and on when training is stopped. We find that weak alignment relative to decoding leads to fragmented skills and lower agreement, while the degradation caused by skill swapping provides an indicator of training convergence. We discuss these findings in detail in Supp.~\ref{suppl:sensitivity}.





\subsection{Latent skills for policy learning}
\label{subsec:policy_learning}

\begin{table}[t]
    \centering
    \caption{\textbf{Latent skills for policy learning.} Success rates (\%) are reported as mean $\pm$ sample standard deviation over three runs. Avg. is the equally weighted mean across the four LIBERO suites.}
    \label{tab:policy_learning}
    \fontsize{8}{11}\selectfont
    \setlength{\tabcolsep}{1pt}
    \renewcommand{\arraystretch}{1.3}
    \def\resultcell#1#2{\mbox{#1{\normalfont\fontsize{5.5}{7}\selectfont\textpm{}#2}}}
    \begin{tabular}{@{}lccccc@{}}
        \hline
        Model & Goal & Spatial & Object & Long & Avg. \\
        \hline
        \textit{WISH} & {\bfseries \resultcell{94.6}{1.7}} & {\bfseries \resultcell{87.9}{0.9}} & {\bfseries \resultcell{88.7}{5.8}} & {\bfseries \resultcell{79.5}{1.9}} & \textbf{87.7} \\
        Only $q$ \emph{abl.} & \resultcell{92.1}{2.9} & \resultcell{86.6}{2.4} & \resultcell{68.5}{7.8} & \resultcell{70.7}{4.4} & 79.5 \\
        Only $\pi$ \emph{abl.} & \resultcell{94.3}{0.3} & \resultcell{82.1}{3.0} & \resultcell{54.3}{5.2} & \resultcell{77.5}{1.6} & 77.1 \\
        Action \emph{abl.} & \resultcell{94.1}{1.4} & \resultcell{74.6}{1.9} & \resultcell{76.1}{12.5} & \resultcell{67.2}{11.2} & 78.0 \\
        Direct LA \emph{abl.} & \resultcell{93.5}{3.3} & \resultcell{80.0}{2.8} & \resultcell{74.3}{15.8} & \resultcell{75.1}{1.7} & 80.7 \\
        HiLAM & \resultcell{93.2}{3.3} & \resultcell{79.9}{0.8} & \resultcell{51.3}{23.3} & \resultcell{74.5}{6.2} & 74.7 \\
        BooST & \resultcell{94.5}{2.4} & \resultcell{80.1}{7.4} & \resultcell{63.1}{12.7} & \resultcell{61.7}{6.8} & 74.8 \\
        SkillDiffuser & \resultcell{84.9}{4.9} & \resultcell{76.5}{11.0} & \resultcell{55.6}{5.1} & \resultcell{67.1}{5.7} & 71.0 \\
        \hline
    \end{tabular}
    \vspace{-7pt}
\end{table}

We evaluate the learned latent skill representations on LIBERO, which is held out for latent skill learning. We use the Goal, Spatial, Object, and Long suites, each containing 10 tasks, with 50 rollouts per task.

For fair comparison, all methods use the same hierarchical policy architecture and training hyperparameters, adapted from BooST~\cite{lee2026boost}, which draws inspiration from BAKU~\cite{haldarBAKUEfficientTransformer2024a}. Each latent skill model is frozen, and its extracted latent skill sequences supervise a downstream high-level policy. The high-level policy is then frozen while a downstream low-level policy is trained to predict LIBERO action sequences (Supp.~\ref{suppl:evaluation_protocols}). As shown in Table~\ref{tab:policy_learning}, \textit{WISH} achieves the highest mean performance across all four suites, demonstrating the effectiveness of our latent skills against others.

%% file: Secs/5_discussions.tex
\section{Discussions}
\label{sec:discussions}

We learn instruction-aligned latent skills and variable-length segmentation from videos without action labels. Combined with DiLA, the learned policy forms \emph{WISH}, a hierarchical world model that generates video through latent skills and latent actions given instructions. Experiments show skill-code control and improvements in language-conditioned generation, human-to-robot video transfer, and downstream policy learning on LIBERO.

\paragraph{Limitations.} Skill learning relies on relatively consistent agent morphology within each dataset and can be hindered by camera motion or other visual variation entangled in latent actions. Differences in reconstruction difficulty across datasets may require retuning the balance between reconstruction and pathway alignment. Dataset composition also shapes the shared skill space, making scaling to larger, more diverse data mixtures an open direction.


%% file: Secs/X_suppl.tex
\clearpage
\maketitlesupplementary
\appendix

\section{Implementation Details}
\label{suppl:implementation}

\subsection{Model Parameters}
\label{suppl:model_parameters}
Our latent skill model contains approximately 12.17M trainable parameters. We use the frozen DINOv2 ViT-B/14 with registers~\cite{oquab2023dinov2,darcetVISIONTRANSFORMERSNEED2024} to encode visual observations. Task instructions are encoded by the frozen FLAN-T5-Base~\cite{chung2024scaling}. Table~\ref{tab:skill_model_parameters} summarizes the latent skill model parameters.

\paragraph{DiLA training.}
We retrain DiLA~\cite{zhang2026dila} with 64-dimensional latent actions, instead of the original 256 dimensions, by changing the inverse model's output layer and the forward model's input dimension. Training uses an equally sampled mixture of five sources: BridgeData V2, RT-1, LIBERO-90, and the human and robot portions of Human2Robot. We sample temporal strides from 1 to 5, 1 to 3, 1 to 10, 5 to 20, and 5 to 20 frames for the five sources, respectively. DiLA is trained for 60k steps on 16-frame clips, followed by 10k steps with one-step and autoregressive objectives, and a further 1k steps on 32-frame clips. The resulting model is frozen for latent action extraction and video generation in \emph{WISH}.

\begin{table}[t]
\centering
\caption{\textbf{Latent skill model parameters.} }
\label{tab:skill_model_parameters}
\small
\begin{tabular}{@{}lr@{}}
\hline
Component / parameter & Value \\
\hline
\multicolumn{2}{@{}l}{\textbf{Inputs and pretrained encoders}} \\
Training clip & 16 frames / 15 latent actions \\
DINOv2 image & $224\times224\times3$ \\
DINOv2 feature dimension & 768 \\
Language feature dimension & 768 \\
Latent action dimension $d_a$ & 64 \\
\multicolumn{2}{@{}l}{\textbf{Oracle encoder $q$}} \\
Transformer depth & 1 \\
Hidden dimension & 256 \\
Attention heads & 8 \\
Attention head dimension & 64 \\
\multicolumn{2}{@{}l}{\textbf{High-level policy $\pi_h$}} \\
Transformer depth & 4 \\
Hidden dimension & 256 \\
Attention heads & 8 \\
Attention head dimension & 64 \\
Visual feature projection & $768\rightarrow256$ \\
Visual pooling queries & 4 \\
Visual pooling heads & 4 \\
Visual tokens per frame & 4 tokens $\times$ 256 dimensions \\
Language slots & 4 \\
Language-slot offset scale & 0.1 \\
\multicolumn{2}{@{}l}{\textbf{Latent skill representation}} \\
VQ codebook size $K$ & 10 \\
VQ code dimension & $64$ \\
Residual coordinate dimension $d_r$ & 8 \\
Residual projection & $8\rightarrow64$ \\
Residual norm cap $\rho$ & 0.25 \\
Soft assignment temperature $\tau$ & 0.5 \\
EMA decay & 0.99 \\
\multicolumn{2}{@{}l}{\textbf{Low-level policy $\pi_l$}} \\
Transformer depth & 4 \\
Hidden dimension & 256 \\
Attention heads & 8 \\
Attention head dimension & 64 \\
Observation pooling queries & 1 \\
Observation pooling heads & 4 \\
Observation bottleneck & $256\rightarrow32\rightarrow256$ \\
\hline
\end{tabular}
\end{table}

\paragraph{Task-conditioned visual pooling.}
The DINOv2 patch features are projected from 768 to 256 dimensions and normalized before pooling. Four attention-pooled language slots are added, with scale 0.1, to four learnable visual pooling queries. The resulting queries cross-attend to the visual patch features to produce four visual tokens per frame. Language features also condition the causal temporal Transformer through FiLM~\cite{perezFiLMVisualReasoning2018}.

\paragraph{Observation bottleneck.}
Visual features are pooled and passed through a $256\rightarrow32\rightarrow256$ bottleneck. The resulting observation features are normalized to unit RMS and provided to the low-level policy $\pi_l$ as observation tokens. In $\pi_l$'s causal Transformer, observation and skill features are represented as separate tokens. At each attention layer, the observation value vectors are multiplied by the same learned gate $g_{\mathrm{obs}}=0.3\tanh(\alpha_{\mathrm{obs}})$, where $\alpha_{\mathrm{obs}}$ is a scalar initialized to 1. During training, we drop $\pi_l$'s observations per clip with probability 0.3 to encourage skill use. Both pathways share the same mask.

\subsection{Training Details}
\label{suppl:training_details}
We train with distributed data parallelism on three NVIDIA A100 GPUs with 80 GB each. The global batch size is 192, with 64 clips per GPU. Each per-GPU batch contains 31 BridgeData V2, 31 RT-1, one Human2Robot human, and one Human2Robot robot clip, with temporal sampling strides of 2, 2, 20, and 20, respectively. The batch composition reflects the number of task types in each training dataset, while the sampling strides account for their different frame rates to obtain roughly comparable motion between sampled frames. 

To avoid repeated DiLA inference during training, we precompute and cache the 15 latent actions for each 16-frame training window. For extraction, we add repeated boundary frames as context and retain only the latent actions corresponding to transitions within the original window (four copies of the first frame and three copies of the last frame are added to reduce effects related to temporal position within the window). DiLA and the visual and language encoders remain frozen; visual feature extraction uses BF16, while the trainable latent skill model uses FP32.

We use AdamW with a constant learning rate of $10^{-4}$, weight decay $10^{-5}$, and $(\beta_1,\beta_2)=(0.9,0.999)$. The gradient norm is clipped at 6. We use random seed 42 and train the latent skill model for 25k steps. The total objective uses $\lambda_{\rm rec}=2$, $\lambda_{\rm code}=2$, $\lambda_{\rm feat}=0.1$, $\lambda_{\rm res}=0.01$, and $\lambda_{\rm prior}=0.01$. The reconstruction cosine coefficient is $\lambda_{\rm cos}=0.01$. The commitment weight is warmed up over the first 500 updates to 1; the quantizer's internal commitment coefficient is 0.25. Both pathways contribute equally to reconstruction.

\paragraph{Codebook updates and dead-code revival.}
Both pathways contribute features with equal branch weights to EMA updates and dead-code revival. Starting at step 100, a code becomes eligible for reinitialization after 100 consecutive updates with cross-device weighted assignment count below 1, subject to a 100-update cooldown. Replacement features are sampled from valid current-batch features according to the pathway weights, perturbed by Gaussian noise with standard deviation 0.05, and L2-normalized; the associated EMA state is reset.

\subsection{Ablation Models}
\label{suppl:ablation_models}
\paragraph{Only-$q$.}
Compared with \emph{WISH}, only-$q$ removes the high-level policy $\pi_h$ and learns skills solely from latent-action sequences through the oracle encoder $q$. The low-level policy $\pi_l$ retains its observation input and reconstructs latent actions from the inferred skills. The codebook is updated using oracle features, and the cross-pathway losses $\mathcal L_{\mathrm{align}}$ and $\mathcal L_{\mathrm{res}}$ are removed. The remaining $\mathcal L_{\mathrm{rec}}$, $\mathcal L_{\mathrm{prior}}$, and $\mathcal L_{\mathrm{commit}}$ use the single available pathway, with the same weights as \emph{WISH}. We use the same number of training steps, optimizer, batch size, and data sampling as \emph{WISH}.

\paragraph{Only-$\pi$.}
Only-$\pi$ removes the oracle encoder $q$ and predicts skills solely from observations and language instructions. As in \emph{WISH}, the low-level policy $\pi_l$ reconstructs latent actions from the predicted skills and observation features. The codebook is updated using high-level policy $\pi_h$ features, and $\mathcal L_{\mathrm{align}}$ and $\mathcal L_{\mathrm{res}}$ are removed. The remaining $\mathcal L_{\mathrm{rec}}$, $\mathcal L_{\mathrm{prior}}$, and $\mathcal L_{\mathrm{commit}}$ use the single available pathway, with the same weights as \emph{WISH}. We use the same number of training steps, optimizer, batch size, and data sampling as \emph{WISH}.

\paragraph{Action.}
The \emph{Action} variant retains \emph{WISH}'s two-pathway skill learning and representation, but replaces DiLA latent actions with ground-truth action representations derived from each embodiment's recorded states. For each interval between sampled observations, the oracle encoder $q$ receives a chunk of embodiment-specific actions, which the low-level policy $\pi_l$ reconstructs. Chunks contain up to 20 transitions; unused slots and dimensions are masked. We use the same number of training steps, optimizer, batch size, and data sampling as \emph{WISH}. With this different input representation, stronger alignment is needed to better align the two pathways, so we set $\lambda_{\mathrm{feat}}=10$ and $\lambda_{\mathrm{res}}=1$. All other objective weights follow \emph{WISH}.

\paragraph{Direct LA.}
Direct LA bypasses \emph{WISH}'s latent skill representation and low-level policy $\pi_l$. Instead, it applies latent actions extracted from the human demonstration directly to the same frozen DiLA in the robot scene.

\paragraph{LA policy.}
The LA policy replaces \emph{WISH}'s hierarchical policy with a single causal Transformer that predicts latent actions directly from observation history and language instructions. It uses task-conditioned visual pooling and an eight-layer Transformer with FiLM in the first four layers and an FFN multiplier of 4.5. The LA policy has 11.116M trainable parameters, comparable to the 11.102M parameters in \emph{WISH}'s hierarchical inference pathway; both counts exclude the frozen encoders and DiLA, and the latter also excludes the training-only oracle encoder $q$. The LA policy is trained with the latent-action reconstruction loss $\mathcal L_{\mathrm{rec}}$ and uses the same reconstruction weights, training steps, optimizer, batch size, and data sampling as \emph{WISH}. Both use the same frozen DiLA for video generation.

\subsection{Baseline Models}
\label{suppl:baseline_models}
We retain the baseline methods' model designs and adapt their inputs to the same datasets, episode splits, training windows, sampling strides, and language instruction augmentation as \emph{WISH}. HiLAM~\cite{kim2026hierarchical} uses latent actions extracted by the same frozen DiLA, including the same window-boundary handling. BooST~\cite{lee2026boost} and SkillDiffuser~\cite{liang2024skilldiffuser} use seven-dimensional, dataset-specific ground-truth actions, grouped into chunks between sampled observations and normalized per dataset. All baselines are retrained on the shared datasets until convergence. Table~\ref{tab:baseline_parameters} summarizes the trainable parameter counts.

\begin{table}[t]
\centering
\caption{\textbf{Trainable model parameters across baselines.} Frozen pretrained encoders and DiLA are excluded.}
\label{tab:baseline_parameters}
\small
\begin{tabular}{@{}lr@{}}
\hline
Model & Parameters \\
\hline
\emph{WISH} latent skill model & 12.17M \\
HiLAM & 19.82M \\
BooST skill model & 11.13M \\
SkillDiffuser & 60.57M \\
\hline
\end{tabular}
\end{table}

\section{Datasets and Language Instructions}
\label{suppl:datasets_language}

\subsection{Dataset Details}
\label{suppl:dataset_details}
We use RT-1, BridgeData V2, and Human2Robot for latent skill learning, and LIBERO for downstream policy learning. These datasets span distinct robot embodiments and include human demonstrations. The latent skill model is trained on visual observations and language instructions without ground-truth action or latent skill segmentation labels.

\paragraph{RT-1.}
RT-1~\cite{brohan2022rt} contains approximately 130k real-world robot demonstrations covering more than 700 tasks, collected using Everyday Robots mobile manipulators in office kitchen environments. Tasks include picking and placing objects, opening and closing drawers, and moving objects relative to one another. Its diverse language instructions and manipulation behaviors provide examples of how similar behaviors are executed under different task goals and visual contexts.

\paragraph{BridgeData V2.}
BridgeData V2~\cite{walke2023bridgedata} contains 60,096 trajectories collected with a WidowX 250 robot arm across 24 environments, with variation in objects, camera viewpoints, and workspace layouts. It covers behaviors such as picking and placing, pushing, sweeping, and folding, with natural language task instructions. This diversity supports learning latent skill representations across varied objects and visual contexts.

\paragraph{Human2Robot.}
Human2Robot~\cite{xie2025human2robot} provides paired videos of human hands and a 7-DoF xArm robot collected through VR-based teleoperation. A Meta Quest 3 headset tracks human hand movements, which are retargeted to control the robot while synchronized videos are recorded. We use the v1 release and retain episodes with task instructions supplied by Robometer~\cite{LiangA-RSS-26}.
Duplicate episode content and a known instruction mismatch are excluded. Both domains are used for latent skill learning. Their temporal correspondence also provides paired robot reference videos for quantitatively evaluating human-to-robot latent skill transfer.

\paragraph{LIBERO.}
LIBERO~\cite{liu2023libero} is a simulated manipulation benchmark using a Franka Panda robot arm, with language-specified tasks that vary in spatial relationships, objects, and goals. We evaluate downstream policy learning on the Spatial, Object, Goal, and Long suites, each containing 10 tasks. No LIBERO data are used for latent skill learning. Although DiLA pretraining includes LIBERO-90, none of the four downstream evaluation suites is used to train DiLA or the latent skill model. Demonstrations from these suites are used only for downstream policy learning, with the latent skill model frozen.

\subsection{Language Instruction Augmentation}
\label{suppl:language_augmentation}
Task instructions differ across datasets in granularity, phrasing, and repetition: some describe individual episodes, whereas others reuse fixed instructions across a task category. To reduce reliance on dataset-specific wording and broaden coverage of equivalent expressions, we normalize and diversify task instructions while preserving their semantics. Each BridgeData V2 and RT-1 episode is assigned one instruction. Because Human2Robot contains fewer tasks and episodes, we assign eight distinct phrasings to each episode, shared by its paired human and robot views. During training, each sampled window is paired with an instruction selected uniformly from its episode's candidates. The instruction assigned to a BridgeData V2 or RT-1 episode therefore remains fixed across repeated visits.

We design shared rules for instruction normalization and diversification, using OpenAI Codex to assist with rule implementation, candidate generation, and review.

\paragraph{Style normalization.}
We normalize task instructions across datasets using the following rules:
\begin{itemize}
    \item Correct clear spelling errors and repeated words, and remove unnecessary whitespace.
    \item Retain stylistic variation while approximately balancing four formats within each data source: lowercase or sentence case, each with or without a final period.
    \item Express tasks using shared rules across datasets to reduce dataset-specific wording.
\end{itemize}

\paragraph{Semantics-preserving diversification.}
We generate equivalent expressions according to the following principles:
\begin{itemize}
    \item Preserve the action type, manipulated objects and their necessary attributes, spatial relations, start and end locations, and any explicitly required action order.
    \item Introduce lexical and syntactic variants. For example, ``move the apple near the coke can,'' ``reposition the apple near the coke can,'' and ``the apple should be moved near the coke can'' describe the same task. Episodes sharing a task can receive different expressions from a shared candidate pool.
    \item Apply only conservative normalization to instructions that cannot be reliably parsed.
\end{itemize}

We programmatically check the generated candidates for semantic and formatting constraints and verify their episode assignments and paired-view consistency. Unclear or potentially incorrect instructions are manually reviewed against source videos; confirmed errors are corrected or the affected episodes are excluded. We retain the original instructions and correction records. All candidate instructions fit within the 64-token input limit of FLAN-T5.

\begin{figure*}[!t]
    \section{Additional Results}
    \label{suppl:additional_results}
    {\raggedright Figs.~\ref{fig:supp_edit_code}--\ref{fig:supp_task_comparison} provide additional qualitative results. Additional video results are available in \texttt{WISH\_video\_supplement.html}.\par}

    \vspace{7em}
    \centering
    \includegraphics[width=1.0\linewidth]{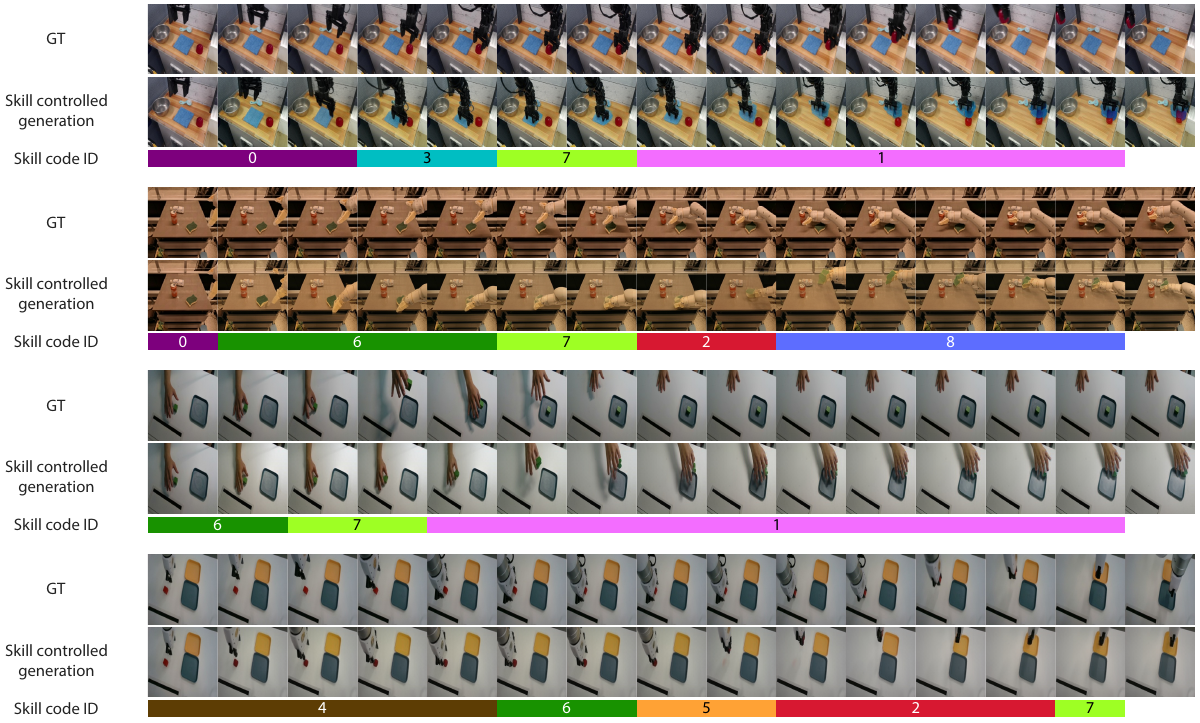}
    \caption{\textbf{Latent skill code control.} Starting from an initial observation, \emph{WISH} generates a sequence by applying selected latent skill codes and switching between them over time. The controlled generations perform tasks different from those in the reference sequences. From top to bottom: the robot moves the blue cloth instead of the red object; the robot moves the sponge instead of picking up the coke bottle; the human places the block at a different location; and the robot places the block in a different plate. Colored bars indicate the selected latent skill code IDs.}
    \label{fig:supp_edit_code}

\end{figure*}

\begin{figure*}[!t]
    \centering
    \includegraphics[width=0.8\linewidth]{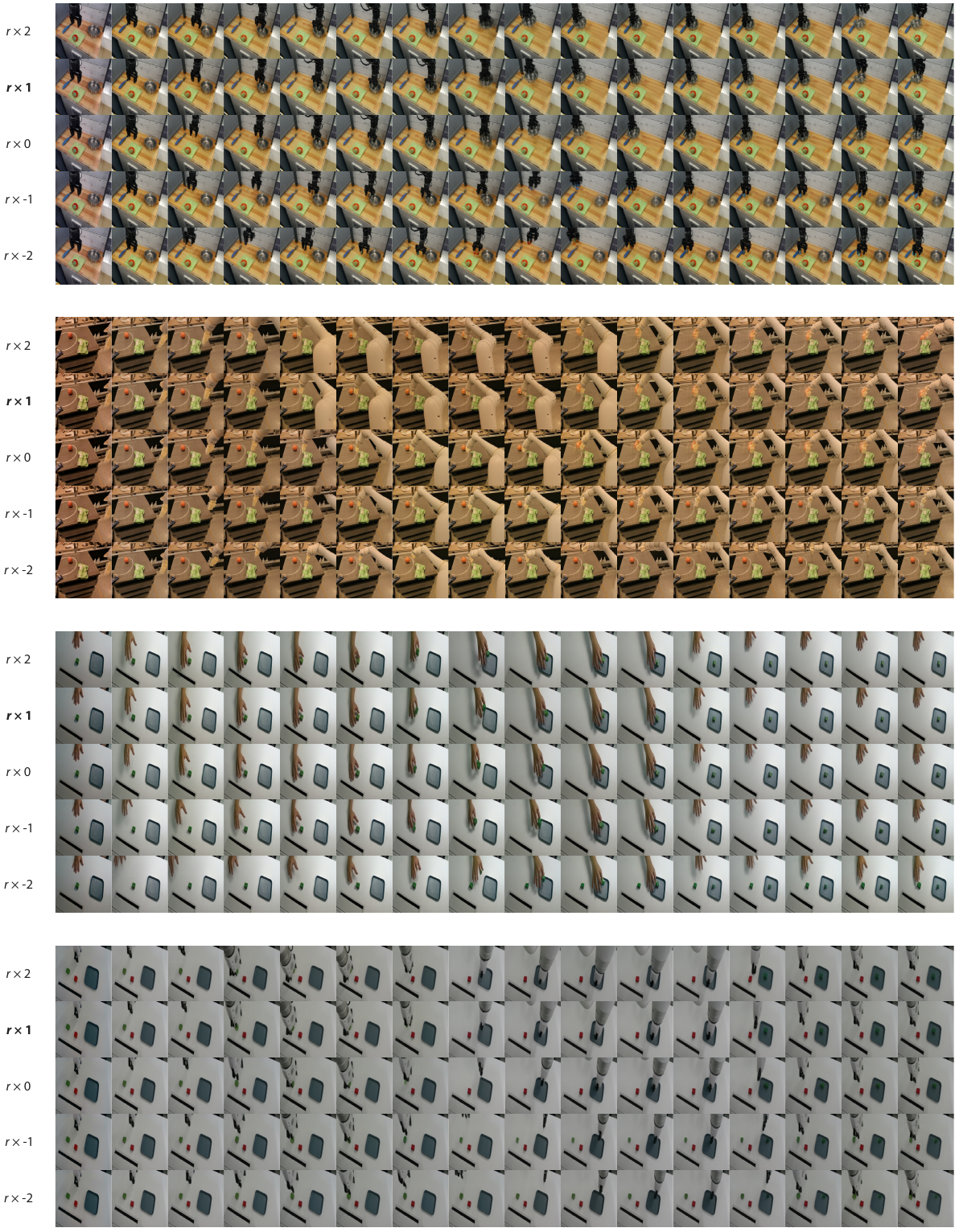}
    \caption{\textbf{Latent skill residual control.} The latent skill residual has a subtle effect on individual movements, but its influence can accumulate over time: smaller scaling factors yield smaller movements and can prevent an object from being picked up. The sequences show generation with different scaling factors applied to the residual $r$.}
    \label{fig:supp_edit_res}
\end{figure*}

\begin{figure*}[!t]
    \centering
    \includegraphics[width=0.8\linewidth]{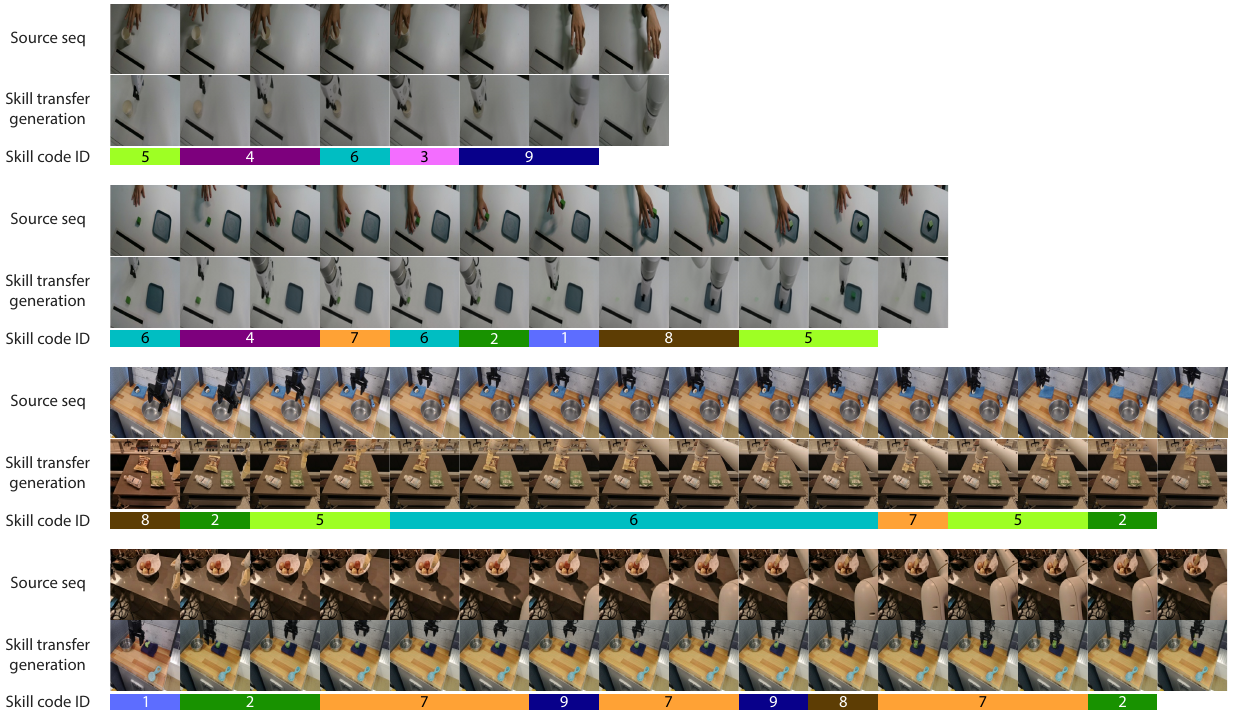}
    \caption{\textbf{Latent skill transfer across embodiments.} Latent skills inferred from a source sequence guide generation from an initial observation of a different embodiment, allowing the target to follow the source motion. The first two examples show human-to-robot transfer; the last two show transfer between robot types in substantially different environments, despite differences in the arms' initial positions and orientations. The generated targets retain their own embodiment. Colored bars indicate the transferred latent skill code IDs.}
    \label{fig:supp_transfer}

\end{figure*}

\begin{figure*}[!t]
    \centering
    \includegraphics[width=0.8\linewidth]{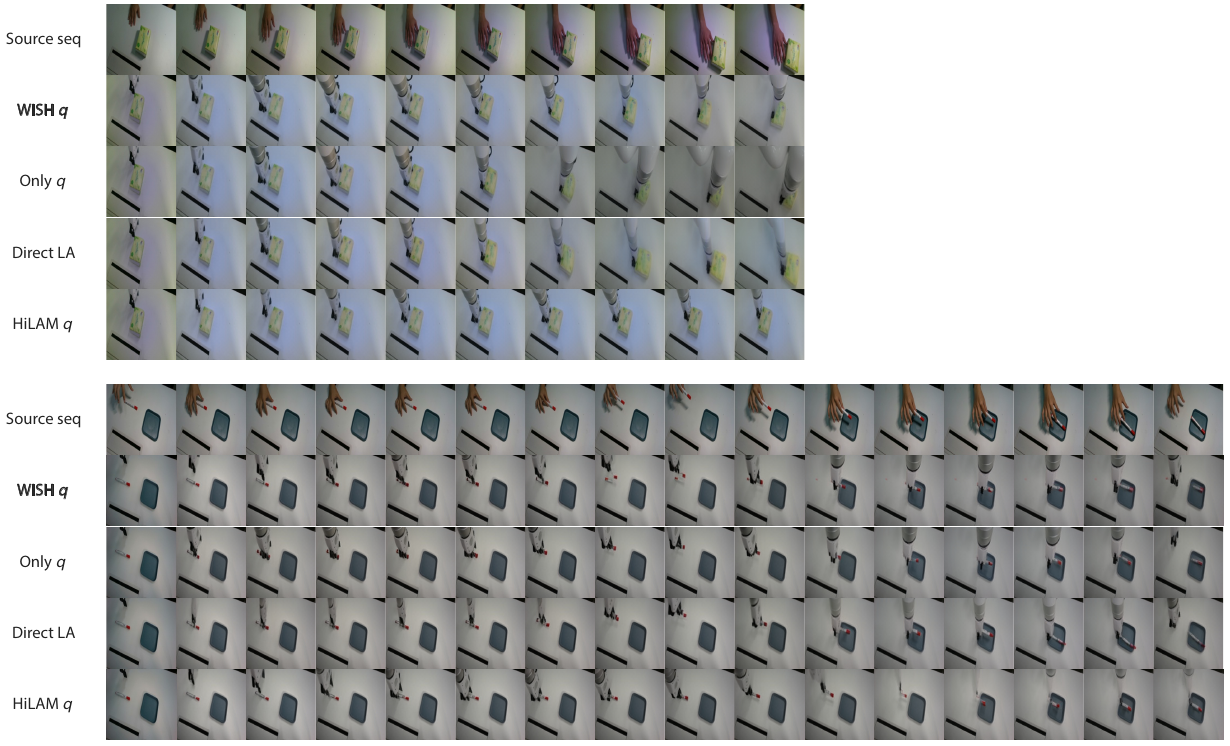}
    \caption{\textbf{Human-to-robot transfer comparison.} A human source sequence guides robot video generation using \emph{WISH}, the only-$q$ ablation, direct latent action transfer, and HiLAM. The label $q$ denotes skill extraction through the oracle encoder. In the first example, the robot in the sequence generated by \emph{WISH} follows the motion in the human source sequence. In the only-$q$ sequence, the tissue packet progressively shrinks; in the direct LA transfer sequence, the robot arm increasingly resembles the human arm; and in the HiLAM sequence, the scene stops changing partway through. In the second example, the robot in the sequence generated by \emph{WISH} again follows the motion in the human source sequence. In the only-$q$ sequence, the robot arm becomes distorted near the end; in the direct LA transfer sequence, the gripper separates and increasingly resembles human fingers; and in the HiLAM sequence, the robot arm disappears.}
    \label{fig:supp_transfer_comparison}
\end{figure*}

\begin{figure*}[!t]
    \centering
    \includegraphics[width=0.95\linewidth]{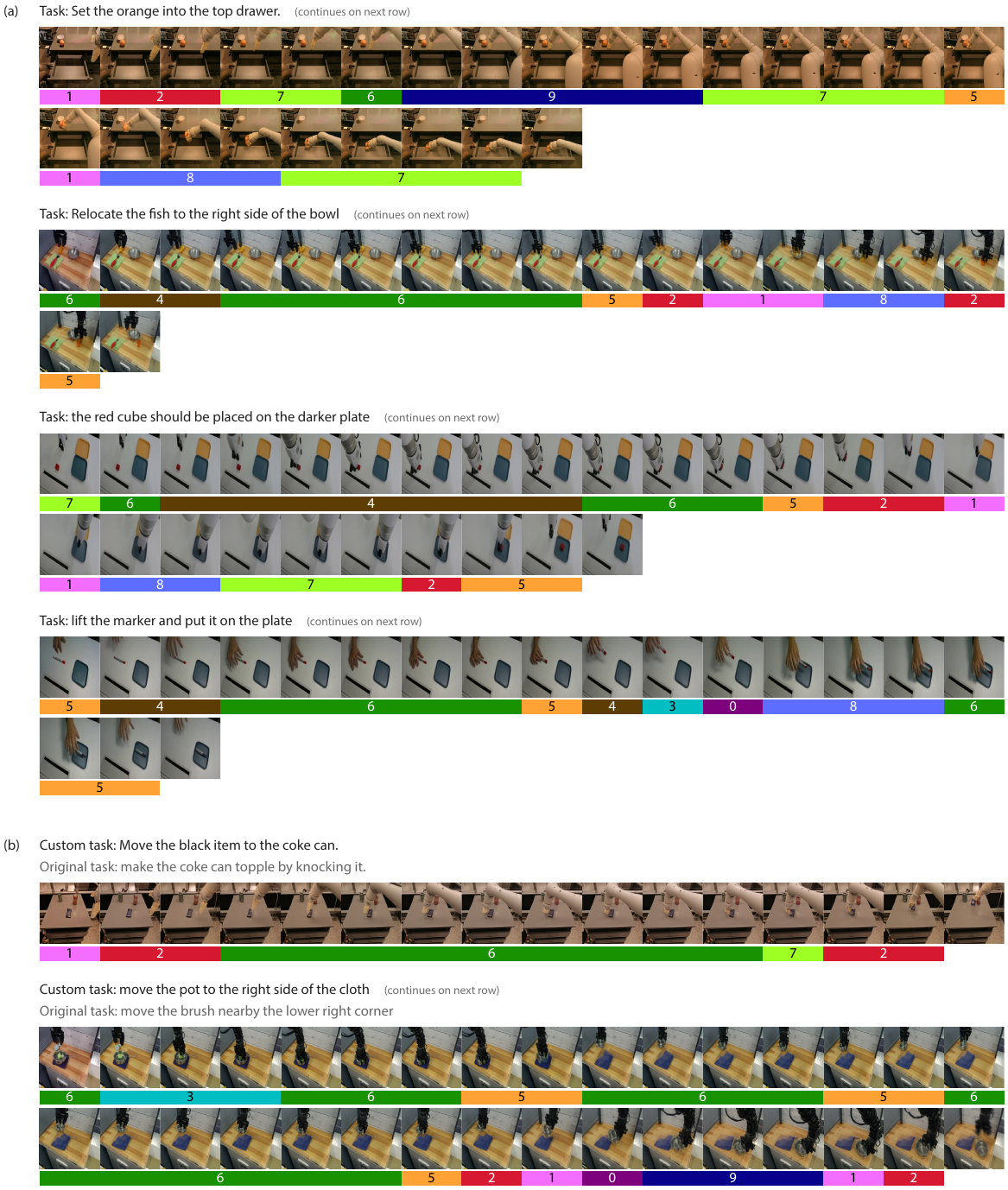}
    \caption{\textbf{Language-conditioned hierarchical generation.} Given an initial observation and a task instruction, \emph{WISH} predicts a latent skill sequence and generates a video through the hierarchical world model. These examples show that \emph{WISH} can select the intended object and move it to the specified location, including locations defined relative to other objects. (a) \textbf{Dataset tasks.} Generations follow task instructions from the dataset. (b) \textbf{User-specified tasks.} Users can specify tasks in their own language style. The shown tasks differ from the original tasks and were not present in the training set for the corresponding layout. The original task is shown for comparison. Colored bars indicate the predicted latent skill code IDs. A sequence continues on the next row when needed.}
    \label{fig:supp_task_generation}

\end{figure*}

\begin{figure*}[!t]
    \centering
    \includegraphics[width=1.0\linewidth]{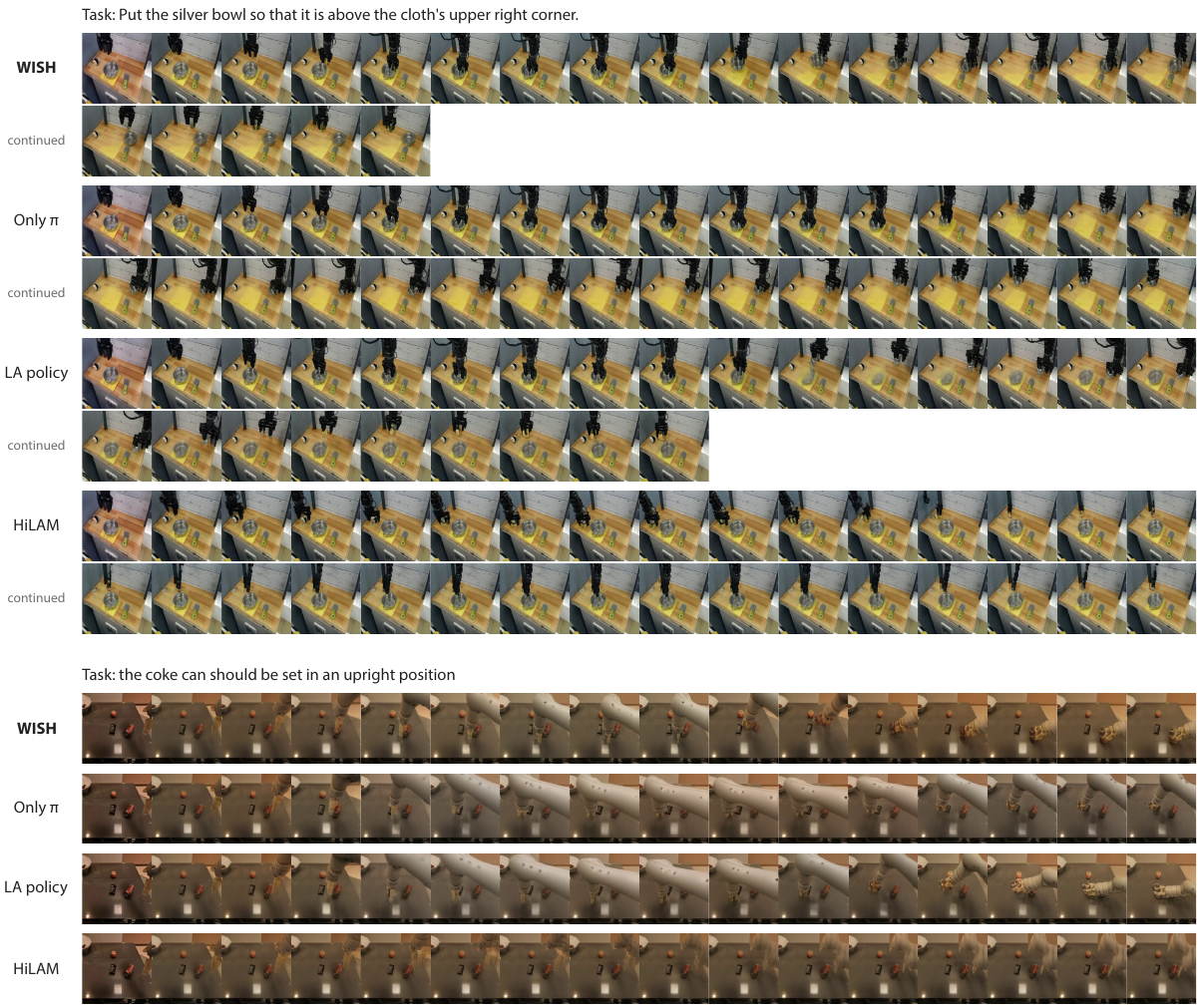}
    \caption{\textbf{Task-conditioned generation comparison.} Given a task instruction and an initial observation, \emph{WISH}, the only-$\pi$ ablation, the latent action policy (LA policy), and HiLAM generate video sequences in the same initial scene. In the first example, the robot in the sequence generated by \emph{WISH} completes the task. In the only-$\pi$ sequence, the robot moves the bowl to the specified location but then moves it away; in the LA policy sequence, the robot reaches the bowl but does not pick it up; and in the HiLAM sequence, the robot arm disappears, then reappears deformed and stops moving. In the second example, the robot in the sequence generated by \emph{WISH} completes the task. In the only-$\pi$ sequence, the robot picks up the unrelated chocolate; in the LA policy sequence, the robot also picks up the chocolate and attempts to turn it over, during which the chocolate changes into a can; and in the HiLAM sequence, the robot arm becomes severely deformed and then stops moving. A sequence continues on the next row when needed.}
    \label{fig:supp_task_comparison}
\end{figure*}

\clearpage
\twocolumn
\raggedbottom

\section{Evaluation Protocols}
\label{suppl:evaluation_protocols}

\subsection{Human-to-Robot Latent Skill Transfer}
We evaluate all 110 human--robot episode pairs across 15 tasks in the Human2Robot test set. For each pair, we deterministically select a centered, temporally aligned window of up to 16 frames, including the initial conditioning frame. \emph{WISH} transfers the latent skill codes $c_{k_t^q}$ and residuals $r_t^q$ inferred from the human demonstration. Generation starts from the robot window's real initial frame and proceeds autoregressively without further ground-truth robot observations.

\paragraph{Metrics.}
The initial conditioning frame and padded frames are excluded from scoring. LPIPS~\cite{zhang2018unreasonable} is averaged over valid future frames within each pair and then equally across pairs. For ECS~\cite{sunVideoCreationDemonstration2024} and FVD~\cite{unterthinerAccurateGenerativeModels2019}, valid future frames are uniformly resampled to 16 frames using nearest-neighbor indices shared by generated and reference videos. We extract 400-dimensional pre-softmax I3D features. ECS averages paired feature cosine similarities, whereas FVD is computed between the sets of generated and reference features.

\paragraph{Aggregation and uncertainty.}
Point estimates use all 110 pairs. We estimate standard errors (SEs) using 2,000 bootstrap resamples of the pairs, preserving generated--reference pairing and using the same resampled indices across models and metrics. Because FVD is computed over video sets, its SE cannot be estimated from per-video FVD scores. We therefore use bootstrap to estimate its SE and apply the same procedure to LPIPS and ECS for consistency. Each SE is the sample standard deviation of the bootstrap estimates.

\subsection{Task-Conditioned Hierarchical Generation}
We evaluate 1,643 task groups, each defined by a unique dataset--original-instruction pair: 1,114 from BridgeData V2, 499 from RT-1, and 15 each from the human and robot domains of Human2Robot. The numbers of task groups differ because the test sets contain different numbers of distinct original instructions. Generation starts from the initial observation and language instruction. Most rollouts contain 32 frames; the generation limit is increased for reference sequences longer than 32 frames.

\paragraph{Metrics.}
Following prior work~\cite{wiedemerVideoModelsAre2025,kimDexterousWorldModels2025}, we use Best-Goal to evaluate goal matching with LPIPS and ECS. For LPIPS, we select the generated frame with the lowest LPIPS to the final reference frame. For ECS, we select the generated 16-frame clip with the highest I3D feature cosine similarity to the final 16-frame reference clip. Generated clips are extracted with stride one; reference future sequences shorter than 16 frames are uniformly resampled. The initial observation is excluded from scoring. LPIPS and ECS select their best matches independently.

Open-end dynamic time warping (OE-DTW)~\cite{tormeneMatchingIncompleteTime2009,xuExpertGenScalableSimtoReal2026} aligns the full reference sequence with a generated prefix. Each metric is aligned independently using frame-level LPIPS or 16-frame clip-level cosine distance as the local cost. We use hard-minimum DTW with symmetric2 step weights: a diagonal step has weight 2, and horizontal and vertical steps have weight 1. There is no additional path-band constraint. The endpoint minimizes the accumulated cost normalized by the sum of the reference and generated-prefix lengths. We report the resulting normalized cost for LPIPS and one minus this cost for ECS.

\paragraph{Aggregation and uncertainty.}
Scores are averaged across augmented instructions within each episode, then across episodes within each task group, and finally equally across all 1,643 groups. Standard errors (SEs) are estimated using source-stratified variance, with the 30 Human2Robot human and robot task groups forming 15 paired statistical units. Stratum weights follow their contributions to the overall mean.
\subsection{Latent Skill Analysis}
\label{suppl:skill_analysis}

\paragraph{Latent skill manifold.}
For the PCA in Fig.~\ref{fig:skill_ana}(a,b), we use the 64-dimensional latent skill $u_t^\pi=c_{k_t^\pi}+r_t^\pi$ from \emph{WISH}'s $\pi$ pathway. We sample 1,500 transition points from each of BridgeData V2, RT-1, and the human and robot domains of Human2Robot, for 6,000 points in total. PCA is fitted jointly after global mean centering, without per-dimension standardization or episode weighting. The first three components explain 62.09\% of the variance; both panels use the same projection.

\paragraph{Latent skill length.}
For Fig.~\ref{fig:skill_ana}(c,d), consecutive time steps with the same latent skill code form a segment. We exclude padded intervals and do not merge segments across window boundaries. Lengths are measured in sampled intervals, with a maximum of 15 per window.

Each episode is assigned a total window weight of one, divided equally among its windows. The mean length is the weighted total number of intervals across episodes divided by the weighted total number of segments. The length distribution is obtained by normalizing weighted segment counts. Error bars on the mean indicate one standard error, estimated using a stratified episode-cluster delta method. 

\subsection{Downstream Policy Learning}
\label{suppl:policy_evaluation}

\paragraph{Downstream policy model.}
We evaluate each representation on four LIBERO suites (Goal, Spatial, Object, and Long). LIBERO is held out during latent skill learning. For each method and suite, we train a separate downstream policy on LIBERO demonstrations and evaluate it in simulation. All methods use the same hierarchical policy architecture, adapted from BooST~\cite{lee2026boost}, which builds on BAKU~\cite{haldarBAKUEfficientTransformer2024a}. The downstream policy is a separate model from \emph{WISH}'s $\pi_h$ and $\pi_l$.

At each time step, the downstream high-level policy predicts a continuous latent skill from a history of images from two camera views and proprioceptive measurements, together with the task instruction. A frozen FLAN-T5-Base encoder~\cite{chung2024scaling} encodes the instruction, and we mean-pool its valid token embeddings to produce a 768-dimensional vector that modulates the high-level visual encoder through FiLM. The downstream low-level policy takes the current images and proprioceptive measurements and uses the projected prediction as a conditioning token. It outputs a chunk of 10 robot control actions. The instruction reaches the low level through the predicted representation. At each time step, proprioception comprises seven arm joint positions and two gripper joint positions.

The two levels have independent visual encoders and Transformers. Each visual encoder uses a truncated ResNet-18 followed by spatial softmax. Each Transformer has four layers, eight attention heads per layer, a hidden width of 256, and dropout of 0.1. Across methods, we adjust the high-level policy output head and the low-level conditioning projection to accommodate the dimension of each representation.

\paragraph{Training.}
We freeze each pretrained representation model and use it to extract a target representation at each time step of the LIBERO demonstrations. For \emph{WISH}, the target is the full skill vector $u_t^\pi = c_{k_t^\pi} + r_t^\pi$ from the top-down pathway, which combines the selected codebook vector and its continuous residual. For Direct LA, the target is the DiLA latent action $z_t$ inferred from consecutive demonstration frames. We first train the downstream high-level policy to regress these targets using mean squared error. We then freeze the trained high-level policy and train the low-level policy to predict the demonstrated 10-step action chunks, conditioning it on the high-level's predictions. Within each suite, all methods use the same observation history configuration and training budget.

\paragraph{Evaluation.}
We adapt the LIBERO~\cite{liu2023libero} evaluation procedure to the downstream hierarchical policy, using the official task environments, predefined initial states, and task success conditions. We evaluate the Goal, Spatial, Object, and Long suites, each with 10 tasks and 50 rollouts per task. Methods use paired initial states and simulator random settings. Each rollout starts with five zero-action stabilization steps, followed by at most 600 control steps at 20 Hz. We report success rate as the proportion of rollouts that satisfy the environment's task success condition. 

\paragraph{Aggregation and uncertainty.}
For each suite, we report the mean success rate and sample standard deviation across three random seeds. Avg. is the equally weighted mean of the four suite means.

\section{Sensitivity Analysis}
\label{suppl:sensitivity}

\paragraph{Alignment strength.}
We jointly scale the code distribution, pre-quantization feature, and residual alignment weights between the two pathways as $(\lambda_{\mathrm{code}},\lambda_{\mathrm{feat}},\lambda_{\mathrm{res}})=\gamma_{\mathrm{align}}(2,0.1,0.01)$, keeping all other settings fixed (Table~\ref{tab:sensitivity_alignment}). With weak alignment, the two pathways show lower code agreement and produce shorter latent skill segments, while reconstruction becomes more sensitive to residual permutation. With overly strong alignment, code sensitivity decreases as observation sensitivity increases, eventually leading to single-code collapse. Between these extremes, $\gamma_{\mathrm{align}}=0.1 \sim 1$ maintains similar reconstruction error, code sensitivity, code usage, and segment length, although residual sensitivity decreases with stronger alignment. Although different datasets may require different alignment strengths, the relatively stable range observed here suggests that tuning at the order-of-magnitude level may be sufficient.

\begin{table*}[!t]
    \centering
    \caption{\textbf{Sensitivity to alignment strength.} The alignment weights $\lambda_{\mathrm{code}}$, $\lambda_{\mathrm{feat}}$, and $\lambda_{\mathrm{res}}$ are jointly scaled by $\gamma_{\mathrm{align}}$. Agreement is the percentage of matching codes between pathways, and the codebook contains ten codes. Intervention results give the percentage increase in $\pi$-pathway MSE relative to the original inputs. Code and residual interventions cyclically shift the respective vectors across valid positions within each validation batch; the observation intervention masks observation tokens in the low-level policy's attention. Latent action reconstruction MSE is in units of $10^{-3}$. Results use checkpoints at 25k updates. Bold indicates the setting used by \emph{WISH}.}
    \label{tab:sensitivity_alignment}
    \footnotesize
    \setlength{\tabcolsep}{2pt}
    \resizebox{\textwidth}{!}{%
    \begin{tabular}{@{}ccccccccc@{}}
        \hline
        \raisebox{-.5\normalbaselineskip}{$\gamma_{\mathrm{align}}$} &
        \raisebox{-.5\normalbaselineskip}{Code agreement (\%)} &
        \raisebox{-.5\normalbaselineskip}{Active codes} &
        \raisebox{-.5\normalbaselineskip}{Mean $\pi$-pathway segment length} &
        \multicolumn{3}{c}{$\pi$-pathway $\Delta$MSE (\%)} &
        \multicolumn{2}{c}{Latent action reconstruction MSE $\downarrow$} \\
        & & & & Permuted codes & Permuted residuals & Masked observations & $q$ pathway & $\pi$ pathway \\
        \hline
        0.01 & 57.03 & 10 & 2.02 & 51.89 & 13.15 & 7.24 \ & 4.383 & 6.031 \\
        0.1 & 65.26 & 10 & 2.28 & 46.83 & 13.75 & 6.42 \ & 4.513 & 6.105 \\
        \textbf{1} & 65.21 & 10 & 2.28 & 45.38 & 7.04 & 10.14 \ & 4.927 & 6.092 \\
        5 & 69.74 & 8 & 2.79 & 23.13 & 0.006 & 21.08 \ & 5.797 & 6.234 \\
        10 & 100.00 & 1 & 15.00 & $\approx 0$ & $\approx 0$ & 37.38 \ & 6.097 & 6.097 \\
        \hline
    \end{tabular}%
    }
\end{table*}

\begin{figure}[tbp]
    \centering
    \includegraphics[width=\linewidth]{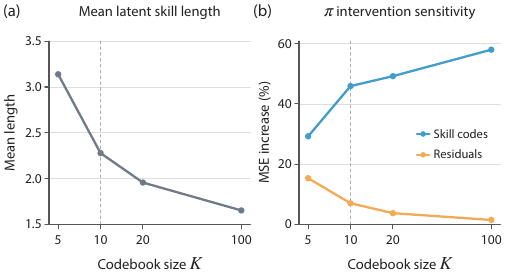}
    \caption{\textbf{Sensitivity to codebook size.} (a) Mean $\pi$-pathway latent skill length. (b) Mean percentage increase in $\pi$-pathway latent action reconstruction MSE when latent skill code vectors $c_{k_t^\pi}$ or residuals $r_t^\pi$ are cyclically shifted across valid positions within each validation batch. Each setting uses a checkpoint at 25k updates. The dotted line marks \emph{WISH}'s codebook size, $K=10$.}
    \label{fig:sensitivity_codebook}
\end{figure}

\paragraph{Codebook size.}
As $K$ increases from 5 to 100, the mean $\pi$-pathway latent skill length decreases from 3.14 to 1.65 transitions, indicating finer segmentation. Reconstruction becomes more sensitive to code permutation and less sensitive to residual permutation (Fig.~\ref{fig:sensitivity_codebook}). The MSE increase from masking observation tokens remains approximately stable across codebook sizes (9.38\%--11.15\%), indicating that the stronger code effect and weaker residual effect do not coincide with increased observation dependence. Meanwhile, $\pi$-pathway latent action reconstruction MSE remains between 0.00600 and 0.00617, with no improvement as capacity increases. All codes are active across the tested codebook sizes, except for $K=100$, where 77 codes are active.

\begin{figure}[tbp]
    \centering
    \includegraphics[width=\linewidth]{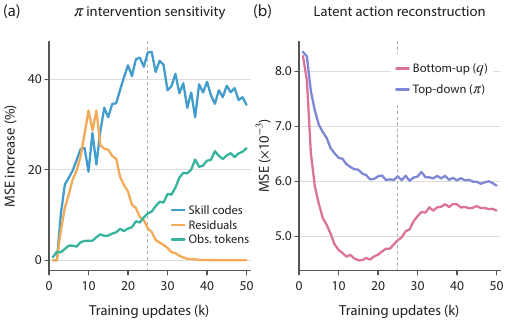}
    \caption{\textbf{Sensitivity during latent skill training.} (a) Mean percentage increase in $\pi$-pathway latent action reconstruction MSE under three interventions. We cyclically shift the latent skill codes $c_{k_t^\pi}$ or residuals $r_t^\pi$ across valid positions within each validation batch, or mask the observation tokens $\tilde v_t$ in the low-level policy's attention. Each intervention changes one input. (b) Reconstruction MSE for both pathways with the original inputs. The dotted line marks the selected \emph{WISH} checkpoint at 25k updates.}
    \label{fig:sensitivity_training}
\end{figure}

\paragraph{Training duration.}
During training, $\pi$-pathway latent action reconstruction becomes increasingly sensitive to latent skill code permutation, reaching its peak around 25k updates (Fig.~\ref{fig:sensitivity_training}(a)). With further training, sensitivity to code and residual permutation decreases, while sensitivity to observation token masking increases. By 25k updates, $\pi$-pathway latent action reconstruction MSE has largely stabilized (Fig.~\ref{fig:sensitivity_training}(b)), and all ten codes remain active. We select the 25k checkpoint of \emph{WISH} for the experiments in this paper because it combines low latent action reconstruction error with near-peak sensitivity to latent skill codes, substantially greater than its sensitivity to residuals or observation tokens.

